\RequirePackage{fix-cm}
\documentclass[10pt,twocolumn,letterpaper]{article}

\usepackage[pagenumbers]{cvpr} 

\usepackage{microtype}

\usepackage{multirow}\usepackage{placeins}

\usepackage{arydshln}
\makeatletter
\expandafter\let\csname endtabular*\endcsname\endtabular
\makeatother

\usepackage{afterpage}
\definecolor{cvprblue}{rgb}{0.21,0.49,0.74}
\usepackage[pagebackref,breaklinks,colorlinks,allcolors=cvprblue]{hyperref}

\def\confName{CVPR}
\def\confYear{2027}

\newcommand{\modelname}{PhysDuo}
\newcommand{\methodname}{\modelname\xspace}

\title{\methodname: Learning Self and Pairwise Contact Dynamics for Compositional Multi-Object Simulation}

\author{Zhuoman Liu$^{1\dagger}$ \quad Shufan Sun$^1$ \quad Chen Wang$^1$ \quad Yin Yang$^2$ \quad Jiatao Gu$^1$ \quad Lingjie Liu$^1$\textsuperscript{*} \\
$^1$University of Pennsylvania \quad $^2$University of Utah \\
{\normalsize\href{https://zhuomanliu.github.io/PhysDuo}{\textcolor[rgb]{1,0.1,0.55}{\texttt{https://zhuomanliu.github.io/PhysDuo}}}}
}

\makeatletter
\patchcmd{\@maketitle}{\vspace*{24pt}}{\vspace*{12pt}}{}{}
\patchcmd{\@maketitle}{\vskip .375in}{\vskip 7pt\vspace*{-26pt}}{}{}
\makeatother

\begin{document}

\twocolumn[{%
  \renewcommand{\twocolumn}[1][]{#1}%
  \maketitle\vspace{-16pt}
  \begin{minipage}{\textwidth}
  \centering
   \includegraphics[width=1.\linewidth]{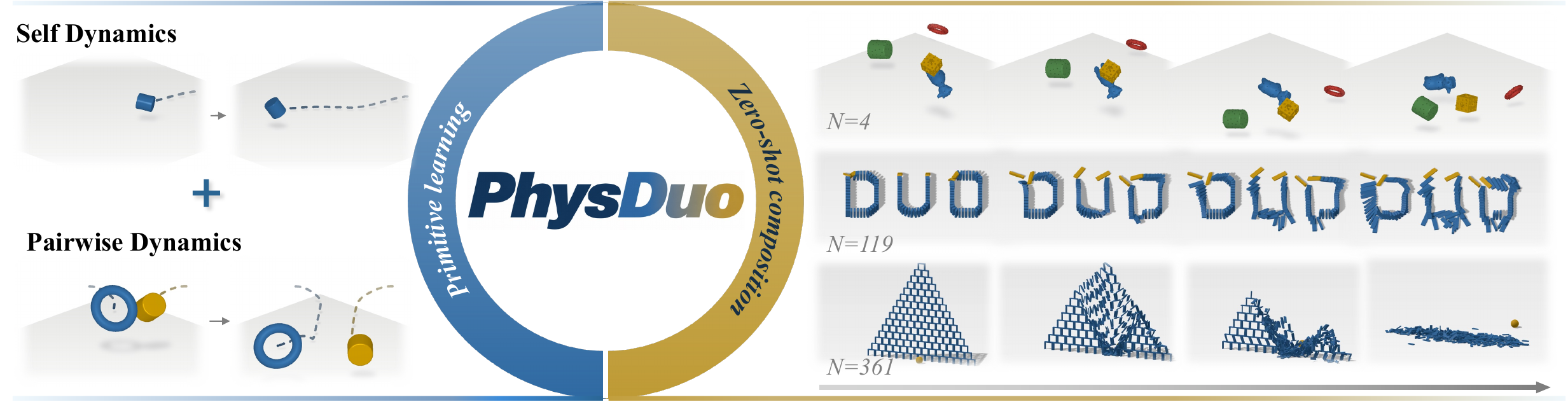}
\captionsetup{hypcap=false,skip=6pt}
\captionof{figure}{We propose \textbf{\modelname}, which learns self dynamics from single-object trajectories and pairwise contact dynamics from two-object interactions, then composes these learned primitives to simulate multi-object scenes with more objects without additional training.}   
   \label{fig:teaser}
\vspace{10pt}
\end{minipage}
}]
\begingroup
\renewcommand{\thefootnote}{\fnsymbol{footnote}}
\footnotetext[1]{Corresponding author. Email: lingjie.liu@seas.upenn.edu}
\endgroup
\begingroup
  \renewcommand{\thefootnote}{\fnsymbol{footnote}}
  \footnotetext[2]{Work done while at Penn.}
\endgroup

\patchcmd{\abstract}{\vspace*{12pt}}{\vspace*{8pt}}{}{}

\begin{abstract}
Neural rigid-body simulation offers the flexibility and efficiency of learned dynamics, but often falls short of classical physics simulation in compositionality and fine-grained collision modeling. To bridge this gap, we introduce \methodname{}, a compositional neural point-cloud simulation that combines the strengths of both paradigms by learning reusable self-dynamics and pairwise contact dynamics from single-object and two-object trajectories, respectively. Our key insight is that contact among many objects is still an interaction between two objects at a time, so neural simulation can be learned from single-object and two-object data.
The timestep-conditioned self-dynamics model autoregressively predicts each object's motion under gravity and floor contact. With this model frozen, the pairwise contact model learns coupled motion responses, constrained by linear momentum and controlled by learned contact gating. During pairwise training and rollout, collision detection identifies contact along the self-predicted motion, and learned pairwise responses revise the predicted positions and angular velocities for autoregressive propagation. During multi-object inference, these responses sequentially update the states of interacting objects, allowing subsequent pair evaluations to account for earlier responses. \methodname{} enables generalization to unseen numbers of objects, while timestep conditioning supports simulation across different strides.
Experiments on MOVi benchmarks demonstrate improved multi-object simulation accuracy and physical plausibility compared with existing neural simulators. We further demonstrate zero-shot generalization to complex scenes containing up to 1,219 objects without additional training.
\end{abstract}
\section{Introduction}
\label{sec:intro}

Predicting how objects move and interact is fundamental to robotics, graphics, and physics-grounded content generation.
Physics-based simulation exploits the compositional property of rigid-body dynamics, modeling individual object motion and resolving contact interactions to simulate complex multi-object systems. Both are formulated per object and per contact rather than per scene, so the same simulator handles any number of objects.

Neural rigid-body simulators offer a flexible, data-driven alternative to classical physics simulation.
Recent advances in neural simulation have demonstrated promising results in learning object dynamics through graph-based interactions~\citep{battaglia2016interaction,mrowca2018hrn,li2019dpinet,kipf2018nri,sanchez2018physics,sanchez2020gns,pfaff2021mgn}.
These approaches incorporate geometric contact representations for rigid bodies~\citep{fignet2022,kim2024hierarchical,hopnet2025}.
Transformer-based models further support point-cloud dynamics prediction~\citep{shao2022tie,wang2025physctrl}, mesh-free rigid-body dynamics~\citep{rigidformer2026}, and world-coordinate vertex trajectory prediction~\citep{physiformer2026}.
Prior work has also demonstrated generalization across object counts and configurations~\citep{battaglia2016interaction,chang2017compositional}, while RigidFormer supports prediction at different simulation time-step sizes~\citep{rigidformer2026}.
However, these methods directly learn contact from multi-object training scenes.
As the number of objects in a scene increases, the range of possible contact situations expands, making comprehensive coverage of the training data increasingly difficult. Inspired by the compositional structure of physics-based simulation, we ask: \textit{can a neural simulator generalize to scenes with more objects by learning only single-object dynamics and pairwise contact responses, thereby reducing the burden for multi-object training}?

Realizing this compositional approach presents two key challenges. First, rigid-body collisions introduce abrupt changes in motion, making the underlying dynamics only piecewise smooth. A neural simulator that predicts motion over a fixed time interval must capture both when a contact occurs within the interval and how it changes the motion. Second, pairwise contacts cannot be treated as independent interactions: resolving one collision changes the motion of the involved objects, which in turn affects their subsequent contacts with other objects. Simply combining independently predicted pairwise responses may therefore fail to capture these dependencies, particularly in scenes with dense or sequential collisions.

\begin{figure*}[t]
  \centering
  \includegraphics[width=1.\linewidth]{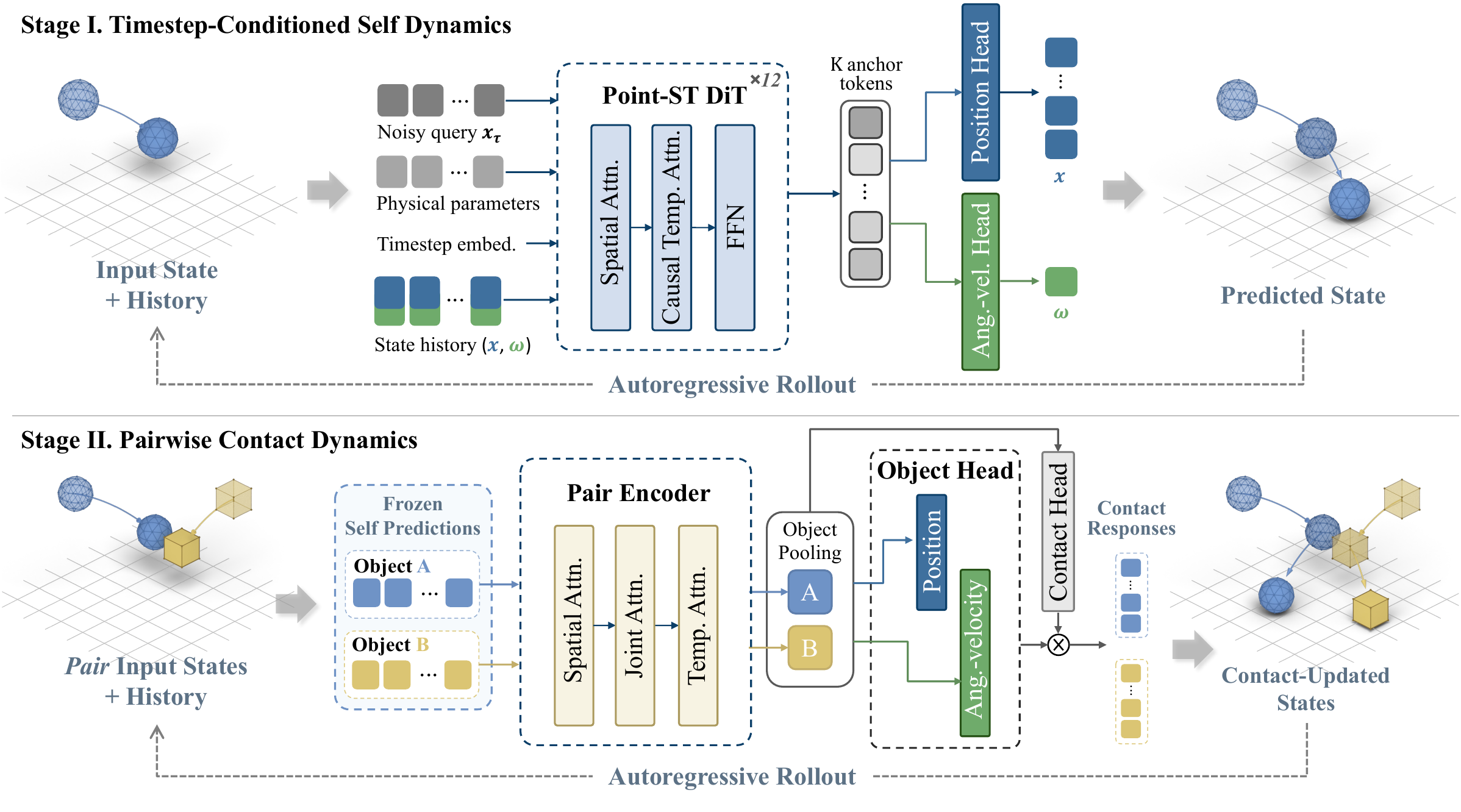}
  \vspace{-25pt}
  \caption{\textbf{Pipeline of \methodname.} \textbf{Stage I} encodes state history and a noisy query using timestep-conditioned spatial and causal temporal attention. Separate heads predict anchor position residuals for rigid reconstruction and an object-level angular velocity residual. \textbf{Stage II} freezes the self model and learns pairwise contact responses, with a linear momentum constraint on translational responses and a contact gate controlling their application. Applying these responses through rigid reconstruction produces contact-updated states, whose point positions and angular velocities are fed back as history for autoregressive rollout.
  }
  \label{fig:pipeline}
  \vspace{-5pt}
\end{figure*}

To this end, we introduce \methodname{}, a compositional neural point-cloud simulator that decomposes rigid-body dynamics into two reusable components: timestep-conditioned self-dynamics and pairwise contact dynamics (Figures~\ref{fig:teaser} and~\ref{fig:pipeline}). We adopt two-stage training to learn these components from single-object and two-object trajectories, respectively. Our key insight is that contact among many objects is still an interaction between two objects at a time, so we can learn from single-object and two-object data and compose learned contact responses in sequence for multi-object simulation. The self-dynamics model autoregressively predicts individual object motion under gravity and floor contact, conditioned on physical parameters, recent state history, and simulation time step. With the self-dynamics model frozen, the pairwise contact model jointly encodes the geometry and motion of two interacting objects to predict their coupled contact responses. A linear-momentum constraint couples their translational responses, while a learned contact gate determines whether the interaction should update their states. Both models predict object positions and angular velocities, enabling consistent state propagation during autoregressive simulation. During pairwise training and rollout, collision detection identifies interacting pairs over the prediction interval. The learned contact responses revise the self-predicted states before they are fed back into the history.

To simulate scenes with arbitrary numbers of objects, \methodname{} sequentially composes the learned pairwise contact responses. At each simulation step, the self-dynamics model first predicts the motion of each object independently. Collision detection identifies interacting pairs over the prediction interval. Pairwise contact responses are applied sequentially, with each interaction updating the states of both objects before subsequent pairs are evaluated using the contact-updated states. This sequential composition allows locally learned collision responses to account for dependencies between contacts, while reusing the same learned dynamics across different numbers of objects.

We evaluate \methodname{} on the MOVi benchmarks~\citep{greff2022kubric} and additional scenes with varying numbers of objects, simulation time-step sizes, and rollout horizons. Despite learning contact dynamics only from two-object interactions, our method generalizes to multi-object scenes without additional training, achieving improved position accuracy and physical plausibility compared with existing neural simulators. We further demonstrate extreme zero-shot generalization to scenes containing up to 1,219 objects using model trained on only single- and two-object dynamics.

Our main contributions are as follows:
\begin{itemize}
    \item A compositional training formulation that learns reusable self-dynamics and pairwise contact dynamics from single-object and two-object trajectories, enabling generalization to complex multi-object scenes without additional training.
    \item An autoregressive self-dynamics model conditioned on recent states to predict temporally scaled position and angular-velocity residuals.
    \item A pairwise contact model that predicts coupled motion responses with momentum-constrained updates and learned contact gating, enabling physically plausible interactions between rigid objects.
    \item A collision-aware pipeline that revises self-predictions with contact responses during pairwise training and sequentially composes them at inference to better handle non-smooth collision dynamics and dependencies between successive interactions.
\end{itemize}

\section{Related Work}
\label{sec:liter}

\noindent\textbf{Neural Rigid-Body Simulation.}
Learned simulators use message passing to predict dynamics on particle and mesh representations~\citep{battaglia2018relational,sanchez2020gns,pfaff2021mgn,han2022subequivariant}.
For rigid bodies, the representation of contact determines how motion is coupled across objects. FIGNet~\citep{fignet2022} constructs collision edges between mesh faces, while HOPNet~\citep{hopnet2025} propagates collision information through a hierarchy of mesh elements and objects.
SDF-Sim~\citep{rubanova2024sdfsim} uses learned signed distance functions to reduce the cost of constructing collision graphs.
RigidFormer~\citep{rigidformer2026} uses cross-object attention and timestep-conditioned anchor predictions to recover rigid motion from point clouds. 
RiCo~\citep{ouyang2026rico} aggregates features from sparse surface-contact neighborhoods within each object to predict its rigid motion.
In contrast, \methodname{} separates timestep-conditioned self-dynamics from pairwise contact dynamics and jointly predicts coupled contact responses for each interacting pair.

\noindent\textbf{Learned Contact Dynamics.}
Contact can be modeled through learned interactions in a graph simulator~\citep{allen2023contact} or through an explicit parameterization of the contact process~\citep{zhong2021contact}.
ContactNets~\citep{pfrommer2021contactnets} learns inter-body signed distances and contact Jacobians, while residual point contact models~\citep{fazeli2020residualcontact} learn residual contact responses relative to analytical predictions. 
EGODE~\citep{yuan2024egode} combines a coupled graph ODE with an event module that estimates collision times and updates the state. 
In \methodname{}, a shared pairwise contact model learns coupled motion responses relative to the predictions of a frozen self-dynamics model. A learned contact gate restricts responses to interacting pairs, while a linear-momentum constraint couples translational responses.

\noindent\textbf{Generative Trajectory Models.}
PhysCtrl~\citep{wang2025physctrl} trains a diffusion transformer to predict 3D point trajectories conditioned on physical properties and external forces to guide video generation. 
PhysiFormer~\citep{physiformer2026} generates full-horizon mesh vertex trajectories in world coordinates, modeling both rigid and elastic motion.
While these methods generate full trajectories, \methodname{} autoregressively predicts individual object motion conditioned on physical parameters, recent state history, and the simulation timestep.
Pairwise contact responses update object states before subsequent predictions.

\noindent\textbf{Compositional Dynamics.}
Interaction Networks~\citep{battaglia2016interaction} model physical systems using shared object and relation functions.
The Neural Physics Engine~\citep{chang2017compositional} aggregates pairwise interaction features per object and demonstrates generalization across object counts in 2D rigid-body scenes.
In 3D scenes, SDF-Sim~\citep{rubanova2024sdfsim} reduces the number of collision edges using implicit shape representations, while RiCo~\citep{ouyang2026rico} restricts cross-object interactions to local surface neighborhoods.
Both generalize from small multi-object training scenes to scenes with hundreds of objects.
All of these methods learn contact from scenes in which several objects interact.
\methodname{} instead learns self-dynamics and pairwise contact responses, and sequentially composes these responses during multi-object inference.
\section{Method}
\label{sec:method}

We introduce \methodname{}, a compositional neural point-cloud simulator that models multi-object rigid-body dynamics through two reusable components: \emph{timestep-conditioned self-dynamics} and \emph{pairwise contact dynamics}.

\vspace{-3pt}
\subsection{Problem Setting}
\label{sec:problem}

We consider a scene of $N$ rigid objects, each represented at time $t$ by a surface point cloud $x_t^i\in\mathbb{R}^{P\times 3}$ and angular velocity $\omega_t^i\in\mathbb{R}^3$.
We denote the state of object $i$ as $s_t^i=(x_t^i,\omega_t^i)$.
Given $H$ historical states $\mathcal H_t^i$, physical parameters $c_i$, and a simulation timestep $\Delta t$, our goal is to predict the next state of every object.

Inspired by the compositional structure of physics-based simulation, we decompose multi-object dynamics into individual object motion and pairwise contact responses.
We first predict the motion of each object independently:
\[
\tilde s_{t+1}^i=f_\theta(\mathcal H_t^i,c_i,\Delta t),
\]
where $f_\theta$ denotes the \emph{self-dynamics model}, which accounts for gravity and floor contact without interactions with other movable objects.
We then compose learned pairwise contact responses to obtain the final multi-object states:
\begin{equation}
\begin{gathered}
\{\hat s_{t+1}^i\}_{i=1}^N
=\mathcal S\!\Bigl(
\{\tilde s_{t+1}^i\}_{i=1}^N,\;g_\phi,\\
\{\mathcal H_t^{ij},c_i,c_j\}_{i<j},\;\Delta t
\Bigr),
\end{gathered}
\label{eq:decomp}
\end{equation}
where $g_\phi$ is a shared pairwise contact model that predicts motion responses between interacting objects. The composition operator $\mathcal S$ sequentially applies $g_\phi$, updating the states of interacting objects before processing subsequent contacts. The pairwise model uses joint motion histories $\mathcal H_t^{ij}$ to capture interactions between objects $i$ and $j$. Both dynamics models share parameters across objects and object pairs, respectively. 

\subsection{Timestep-Conditioned Self Dynamics}
\label{sec:self}

As illustrated in Stage~I of Figure~\ref{fig:pipeline}, the self-dynamics model autoregressively predicts each object's motion from its recent state history, independently of other objects.

\noindent\textbf{Timestep-Conditioned Autoregressive Modeling.}
We build upon the spatiotemporal diffusion transformer PointST-DiT~\citep{wang2025physctrl} and adapt it for conditional next-state prediction using flow matching~\citep{lipman2023flow}.
Given an object's motion history $\mathcal H_t^i$, physical parameters $c_i$, and a simulation timestep $\Delta t$, the model processes a noisy intermediate
query $x_\tau^i$, where $\tau$ denotes the flow-matching interpolation time, distinct from the physical timestep $\Delta t$. For notational convenience, $f_\theta$ denotes the resulting conditional next-state predictor.
Spatial attention captures geometric relationships within the object, while causal temporal attention with rotary positional embeddings~\citep{su2024rope}
models its motion history.

To support simulation at different temporal resolutions, we condition the model on the physical timestep $\Delta t$, which is encoded using a learned embedding and incorporated into the transformer features. During autoregressive simulation, predicted states are fed back into a rolling history containing at most $H$ states.

\noindent\textbf{Anchor-based Rigid Motion Prediction.}
Rather than predicting all point positions jointly, we represent rigid-body motion using a small set of surface anchors.
For clarity, we omit the object index $i$ in the following formulation.
We select $K$ anchors from the initial point cloud $x_0$ using farthest-point sampling~\citep{qi2017pointnetplusplus} and retain their indices $\{a_k\}_{k=1}^K$ throughout the simulation.

We predict anchor positions as residuals relative to a linear extrapolation of recent point motion.
Assuming consecutive states are separated by the same physical timestep $\Delta t$, we estimate the next point positions as
$x_{t+1}^{\mathrm{ext}}=x_t+(x_t-x_{t-1})$.
For locally smooth trajectories, deviations from this extrapolation scale quadratically with the timestep, so we predict a residual scaled by $\Delta t$:
\begin{equation}
q_{t+1,k}
=x_{t+1,a_k}^{\mathrm{ext}}+(\Delta t)^2r_k,
\qquad k=1,\ldots,K.
\label{eq:self-anchor-target}
\end{equation}
Here, $r_k\in\mathbb{R}^3$ is predicted from the corresponding anchor feature and captures motion beyond linear extrapolation, including acceleration and rotational effects.
In parallel, an object-level angular-velocity head aggregates the point features and predicts an angular-velocity residual $r^\omega\in\mathbb{R}^3$:
\begin{equation}
\hat\omega_{t+1}=\omega_t+\Delta t\,r^\omega.
\label{eq:omega}
\end{equation}
The linear timestep scaling reflects the first-order dependence of angular-velocity changes under smooth motion.

Since the predicted anchor positions are not explicitly constrained to preserve rigid-body geometry, we use Kabsch alignment~\citep{kabsch1976solution} to estimate the rigid transformation $(R_t,t_t)$ that best aligns the current anchors $\{x_{t,a_k}\}_{k=1}^K$ with their predicted positions $\{q_{t+1,k}\}_{k=1}^K$.
We then apply this transformation to all points:
\begin{equation}
\hat x_{t+1,p}=R_t x_{t,p}+t_t,
\qquad p=1,\ldots,P.
\label{eq:self-anchor-kabsch}
\end{equation}
The resulting point positions and angular velocity form the next simulation state, and it can further be propagated to future timesteps in the same manner.

\subsection{Pairwise Contact Dynamics}
\label{sec:contact}

The self-dynamics model predicts each object as if it were alone. When two objects collide, the response of each depends on the shape, motion, and physical properties of both. We therefore introduce a shared pairwise contact model that
jointly predicts the responses of two potentially colliding
objects.
As illustrated in Stage~II of Figure~\ref{fig:pipeline}, the pairwise model uses predictions of the frozen self-dynamics model.
Given a pair $(i,j)$, it predicts contact-induced position and angular-velocity residuals for both objects, with a contact gate that determines whether the responses should be applied.
We refer to these residuals as contact responses and to the states obtained by applying them as contact-updated states.

\noindent\textbf{Joint Pairwise Encoding.}
The pairwise encoder takes the point positions, self-predicted displacements, angular velocities, and physical parameters of both objects as inputs.
Spatial attention models the geometry within each object, joint attention exchanges information between the two objects, and temporal attention captures their recent motion histories.
The resulting point features are pooled separately for each object and decoded by shared position and angular-velocity heads.
An additional contact head predicts whether the pair should interact.
By jointly encoding both objects, the model learns coupled contact responses.

\noindent\textbf{Momentum-Constrained Contact Responses.}
For each interacting pair, the position head predicts $K$ anchor displacement residuals relative to the self-dynamics predictions, while the angular-velocity head predicts an object-level angular-velocity residual.
As in the self-dynamics model, these residuals are scaled by $(\Delta t)^2$ and $\Delta t$, respectively.
A key property of physical contact is that the forces exerted by two interacting objects on each other are equal and opposite~\citep{baraff1994contact}.
Inspired by this principle, we impose a mass-weighted balance on the translational components of the predicted pairwise contact responses.

Let $d_{o,k}^{ij}\in\mathbb{R}^3$ denote the timestep-scaled displacement residual of anchor $k$ on object $o\in\{i,j\}$, and let $\bar d_o^{ij}=\frac{1}{K}\sum_{k=1}^K d_{o,k}^{ij}$ denote its mean over the $K$ anchors.
We compute the mass-weighted mean anchor displacement residual and project the predicted residuals as
\begin{equation}
\begin{aligned}
b^{ij}&=\frac{m_i\bar d_i^{ij}+m_j\bar d_j^{ij}}{m_i+m_j},\\
\tilde d_{o,k}^{ij}&=d_{o,k}^{ij}-b^{ij},\qquad o\in\{i,j\}.
\end{aligned}
\label{eq:pair-anchor-proj}
\end{equation}
By removing the mass-weighted common translational component $b^{ij}$, this projection ensures
$m_i(\bar d_i^{ij}-b^{ij})+m_j(\bar d_j^{ij}-b^{ij})=0$,
encouraging momentum-consistent responses.

\noindent\textbf{Contact Gating.}
To control whether the pairwise dynamics should be activated, we introduce a contact gate $\gamma_{ij}$, predicted from the jointly encoded features of both objects, to control whether their contact responses are applied.
Collision detection identifies interacting pairs over the prediction interval. Pairs without detected contact retain their self-predicted states.
For each detected pair, the learned gate controls whether its contact responses are applied to revise the predicted states.
During training, the geometric contact mask provides gate supervision.
We use binary gating during both training and inference, with a straight-through estimator~\citep{bengio2013estimating} for gate gradients during training.

The gated contact responses revise the latest predicted states of the interacting objects. For each object $o\in\{i,j\}$, we update its anchor positions and angular velocity as
\begin{equation}
\begin{aligned}
q_{o,k}^{ij}
&=x_{a_k}^{o,\mathrm{cur}}
+\gamma_{ij}\tilde d_{o,k}^{ij},\\
\omega_o^{\mathrm{new}}
&=\omega_o^{\mathrm{cur}}
+\gamma_{ij}\Delta\omega_o^{ij},
\end{aligned}
\label{eq:pair-contact-update}
\end{equation}
where $x_{a_k}^{o,\mathrm{cur}}$ and $\omega_o^{\mathrm{cur}}$ denote the latest available predicted anchor positions and angular velocity at the target time, initially given by the self-dynamics model, and $\Delta\omega_o^{ij}$ is the predicted timestep-scaled angular-velocity residual.

We then use Kabsch alignment, as in Eq.~\eqref{eq:self-anchor-kabsch}, to recover the updated rigid-body pose from the contact-updated anchors. The contact-updated states are immediately used for subsequent pairwise interactions.

\subsection{Training and Multi-Object Inference}
\label{sec:training-inference}

We train the self-dynamics and pairwise contact models in two stages, using single-object and two-object trajectories, respectively. More details on the model, training, and inference are provided in Appendices~\ref{app:implementation} and~\ref{sec:supp-training}.

\noindent\textbf{Stage I: Self-Dynamics Training.}
We first train the self-dynamics model on single-object trajectories under gravity and floor contact, using conditional flow matching~\citep{lipman2023flow}.
The model is supervised to predict the next object state at variable simulation timesteps.
The training objective is
\begin{equation}
\mathcal L_{\mathrm{self}}
=\mathcal L_{\mathrm{FM}}+\lambda_R\mathcal L_R
+\lambda_\omega\mathcal L_\omega
+\lambda_{\mathrm{cons}}\mathcal L_{\mathrm{cons}}.
\end{equation}
Here, $\mathcal L_{\mathrm{FM}}$ denotes the flow-matching objective, while $\mathcal L_R$ and $\mathcal L_\omega$ supervise the predicted rotation and angular velocity.
The consistency loss $\mathcal L_{\mathrm{cons}}$ encourages agreement between the rotation recovered from the predicted point positions and the rotation obtained by integrating the predicted angular velocity over $\Delta t$.

\noindent\textbf{Stage II: Pairwise Contact Training.}
We then freeze the self-dynamics model and train the pairwise contact model using two-object trajectories with inter-object collisions.

At each unrolled training step, the frozen self-dynamics model predicts the next states from the current histories, and collision detection identifies interacting pairs over the prediction interval.
The pairwise model predicts contact responses that revise the self-predicted states.
The contact-updated states are used to evaluate the training losses and update the histories for subsequent unrolled steps.
The pairwise training objective is
\begin{equation}
\mathcal L_{\mathrm{pair}}
=\lambda_x\mathcal L_x+\lambda_g\mathcal L_{\mathrm{gate}}
+\lambda_v\mathcal L_{\Delta v}
+\lambda_{\Delta\omega}\mathcal L_{\Delta\omega}.
\end{equation}
The four terms supervise the resulting point positions, contact prediction, and contact-induced changes in linear and angular velocity, respectively.

\begin{figure}[t]
    \centering
    \includegraphics[width=\columnwidth]{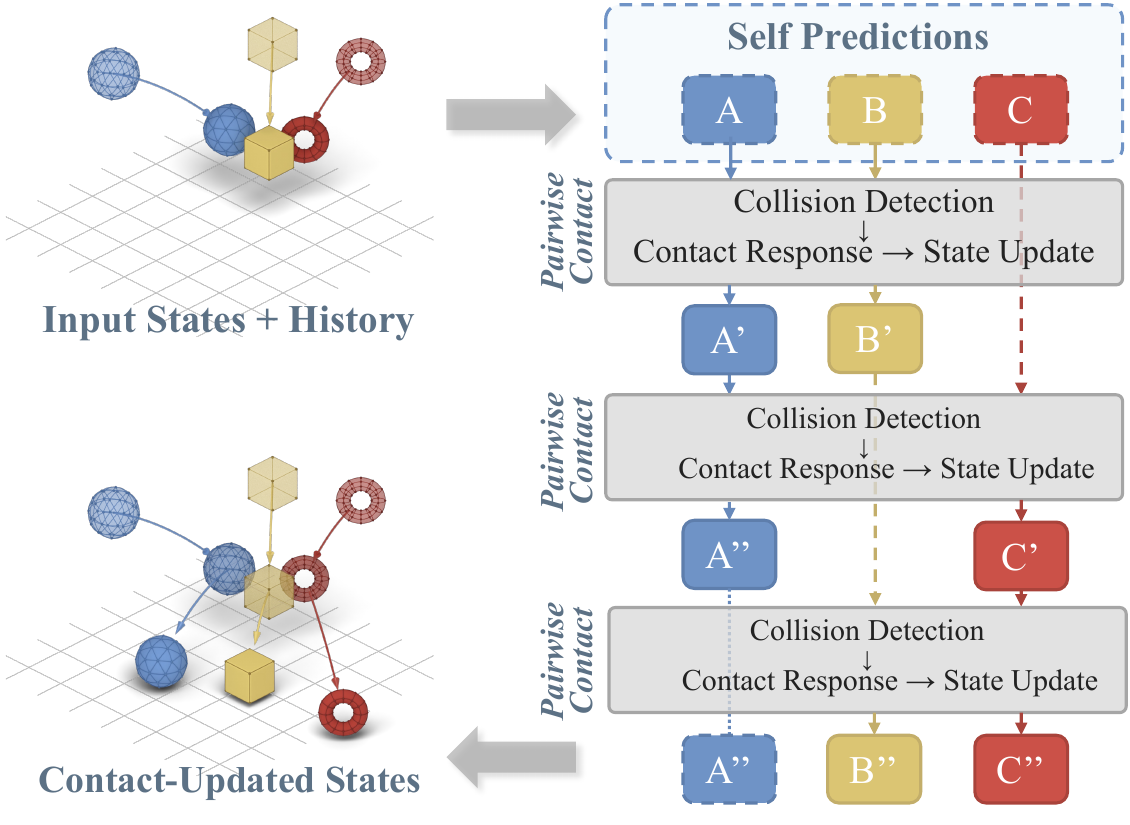}
    \vspace{-20pt}
    \caption{\textbf{Sequential contact composition.} Each pairwise contact response updates the interacting objects after collision detection, allowing subsequent interactions to account for earlier state updates.}
    \label{fig:multi_solver}
    \vspace{-15pt}
\end{figure}

\noindent\textbf{Sequential Composition for Multi-Object Inference.}
At inference, we simulate scenes with any number of objects using the two models trained above (Figure~\ref{fig:multi_solver}). Collisions change linear and angular velocities abruptly (Sec.~\ref{sec:intro}) and a single prediction step cannot capture both the contact timing and the resulting motion. Therefore, we combine collision detection with learned contact responses to revise the predicted states, inspired by time-of-impact-based collision processing in classical rigid-body simulators~\citep{mirtich1995impulse}.
Collision detection is based on geometry information and has no learned parameters: it decides which pairs interact and in which order, and the response is then predicted by the pairwise model.

At each simulation step, the self-dynamics model first predicts the next state of every object independently over $\Delta t$.
For each pair, we check for contact along a rigid-motion interpolation between the current and predicted states using the objects' collision geometry~\citep{redon2002continuous}. The interpolation is used only for collision detection. When contact is detected, the pairwise model predicts coupled contact responses that revise both objects' predicted positions and angular velocities at the target time. Pairs without detected contact retain their predicted states.

For scenes with multiple interacting objects, we process candidate collisions sequentially in the order of their estimated contact times. Each contact response updates the states of the interacting objects before subsequent pairs are evaluated. The resulting states are appended to their respective histories, truncated to the most recent $H$ states for the next autoregressive prediction.
\providecommand{\expTBC}{NA}
\providecommand{\expNA}{NA}
\definecolor{rankred}{RGB}{244,182,182}
\definecolor{rankorange}{RGB}{255,214,153}
\providecommand{\rankfirst}[1]{\textbf{#1}}
\providecommand{\ranksecond}[1]{\underline{#1}}
\providecommand{\expTriple}[3]{#1\,/\,#2\,/\,#3}
\providecommand{\mainTriple}[3]{#1\,/\,#2\,/\,#3}
\providecommand{\mainUnavailable}{\expNA}
\providecommand{\expMissing}{\expTriple{\expTBC}{\expTBC}{\expTBC}}
\providecommand{\expUnavailable}{\expTriple{\expNA}{\expNA}{\expNA}}
\begin{table*}[!t]
\centering
\caption{\textbf{Pair-trained comparison across simulation timesteps.} Each cell reports position RMSE (m) $\downarrow$ / orientation RMSE ($^\circ$) $\downarrow$ / vIoU (\%) $\uparrow$ / penetration (\%) $\downarrow$ / momentum error $\downarrow$. Best results are bolded; at $s=1$, second-best results are underlined.}
\label{tab:main-combined}
\label{tab:main-b-long}
\vspace{-4pt}
\begingroup
\fontsize{8.5}{10}\selectfont
\renewcommand{\rankfirst}[1]{\textbf{#1}}
\renewcommand{\ranksecond}[1]{\underline{#1}}
\setlength{\tabcolsep}{1pt}
\renewcommand{\arraystretch}{1.00}
\begin{tabular*}{\textwidth}{@{\extracolsep{\fill}}clcccc@{}}
\toprule
\textbf{Frame} & \textbf{Method} & $\boldsymbol{s}$ & \textbf{MOVi-A} & \textbf{MOVi-B} & \textbf{MOVi-S}\\
\midrule
\multirow{8}{*}{100} & HOPNet & 1 & \ranksecond{0.578}\hspace{1pt}/\hspace{1pt}\ranksecond{19.37}\hspace{1pt}/\hspace{1pt}29.4\hspace{1pt}/\hspace{1pt}0.46\hspace{1pt}/\hspace{1pt}0.0131 & 0.524\hspace{1pt}/\hspace{1pt}\ranksecond{18.32}\hspace{1pt}/\hspace{1pt}26.7\hspace{1pt}/\hspace{1pt}0.27\hspace{1pt}/\hspace{1pt}0.0110 & 0.560\hspace{1pt}/\hspace{1pt}\ranksecond{14.92}\hspace{1pt}/\hspace{1pt}27.2\hspace{1pt}/\hspace{1pt}0.48\hspace{1pt}/\hspace{1pt}0.0134 \\
  & RigidFormer & 1 & 0.656\hspace{1pt}/\hspace{1pt}32.20\hspace{1pt}/\hspace{1pt}\ranksecond{44.7}\hspace{1pt}/\hspace{1pt}\ranksecond{0.06}\hspace{1pt}/\hspace{1pt}\ranksecond{0.0066} & \ranksecond{0.457}\hspace{1pt}/\hspace{1pt}23.63\hspace{1pt}/\hspace{1pt}\ranksecond{44.2}\hspace{1pt}/\hspace{1pt}\ranksecond{0.04}\hspace{1pt}/\hspace{1pt}\ranksecond{0.0047} & \ranksecond{0.523}\hspace{1pt}/\hspace{1pt}26.55\hspace{1pt}/\hspace{1pt}\ranksecond{48.9}\hspace{1pt}/\hspace{1pt}\ranksecond{0.02}\hspace{1pt}/\hspace{1pt}\ranksecond{0.0057} \\
  & PhysiFormer & 1 & 1.685\hspace{1pt}/\hspace{1pt}29.38\hspace{1pt}/\hspace{1pt}3.9\hspace{1pt}/\hspace{1pt}2.20\hspace{1pt}/\hspace{1pt}0.3795 & 1.651\hspace{1pt}/\hspace{1pt}30.25\hspace{1pt}/\hspace{1pt}2.9\hspace{1pt}/\hspace{1pt}0.95\hspace{1pt}/\hspace{1pt}0.3407 & 1.692\hspace{1pt}/\hspace{1pt}25.94\hspace{1pt}/\hspace{1pt}2.3\hspace{1pt}/\hspace{1pt}1.59\hspace{1pt}/\hspace{1pt}0.4178 \\
  & \textbf{Ours} & 1 & \rankfirst{0.271}\hspace{1pt}/\hspace{1pt}\rankfirst{18.33}\hspace{1pt}/\hspace{1pt}\rankfirst{78.0}\hspace{1pt}/\hspace{1pt}\rankfirst{0.01}\hspace{1pt}/\hspace{1pt}\rankfirst{0.0006} & \rankfirst{0.229}\hspace{1pt}/\hspace{1pt}\rankfirst{17.35}\hspace{1pt}/\hspace{1pt}\rankfirst{76.7}\hspace{1pt}/\hspace{1pt}\rankfirst{0.00}\hspace{1pt}/\hspace{1pt}\rankfirst{0.0005} & \rankfirst{0.211}\hspace{1pt}/\hspace{1pt}\rankfirst{13.47}\hspace{1pt}/\hspace{1pt}\rankfirst{81.8}\hspace{1pt}/\hspace{1pt}\rankfirst{0.01}\hspace{1pt}/\hspace{1pt}\rankfirst{0.0004} \\
\noalign{\vskip 2pt}
\cdashline{2-6}[2pt/2pt]
\noalign{\vskip 2pt}
  & RigidFormer & 5 & 0.588\hspace{1pt}/\hspace{1pt}26.04\hspace{1pt}/\hspace{1pt}47.4\hspace{1pt}/\hspace{1pt}0.02\hspace{1pt}/\hspace{1pt}0.0265 & 0.428\hspace{1pt}/\hspace{1pt}20.55\hspace{1pt}/\hspace{1pt}46.7\hspace{1pt}/\hspace{1pt}0.03\hspace{1pt}/\hspace{1pt}0.0208 & 0.438\hspace{1pt}/\hspace{1pt}21.05\hspace{1pt}/\hspace{1pt}51.0\hspace{1pt}/\hspace{1pt}0.01\hspace{1pt}/\hspace{1pt}0.0250 \\
  & \textbf{Ours} & 5 & \textbf{0.237}\hspace{1pt}/\hspace{1pt}\textbf{17.89}\hspace{1pt}/\hspace{1pt}\textbf{79.4}\hspace{1pt}/\hspace{1pt}\textbf{0.00}\hspace{1pt}/\hspace{1pt}\textbf{0.0025} & \textbf{0.199}\hspace{1pt}/\hspace{1pt}\textbf{16.69}\hspace{1pt}/\hspace{1pt}\textbf{78.1}\hspace{1pt}/\hspace{1pt}\textbf{0.00}\hspace{1pt}/\hspace{1pt}\textbf{0.0021} & \textbf{0.191}\hspace{1pt}/\hspace{1pt}\textbf{13.16}\hspace{1pt}/\hspace{1pt}\textbf{82.3}\hspace{1pt}/\hspace{1pt}\textbf{0.00}\hspace{1pt}/\hspace{1pt}\textbf{0.0017} \\
\noalign{\vskip 2pt}
\cdashline{2-6}[2pt/2pt]
\noalign{\vskip 2pt}
  & RigidFormer & 10 & 0.449\hspace{1pt}/\hspace{1pt}19.21\hspace{1pt}/\hspace{1pt}51.6\hspace{1pt}/\hspace{1pt}0.06\hspace{1pt}/\hspace{1pt}0.0485 & 0.348\hspace{1pt}/\hspace{1pt}\textbf{15.20}\hspace{1pt}/\hspace{1pt}50.4\hspace{1pt}/\hspace{1pt}0.03\hspace{1pt}/\hspace{1pt}0.0375 & 0.365\hspace{1pt}/\hspace{1pt}15.47\hspace{1pt}/\hspace{1pt}54.1\hspace{1pt}/\hspace{1pt}\textbf{0.00}\hspace{1pt}/\hspace{1pt}0.0497 \\
  & \textbf{Ours} & 10 & \textbf{0.233}\hspace{1pt}/\hspace{1pt}\textbf{17.04}\hspace{1pt}/\hspace{1pt}\textbf{79.2}\hspace{1pt}/\hspace{1pt}\textbf{0.00}\hspace{1pt}/\hspace{1pt}\textbf{0.0055} & \textbf{0.199}\hspace{1pt}/\hspace{1pt}16.15\hspace{1pt}/\hspace{1pt}\textbf{77.9}\hspace{1pt}/\hspace{1pt}\textbf{0.00}\hspace{1pt}/\hspace{1pt}\textbf{0.0043} & \textbf{0.189}\hspace{1pt}/\hspace{1pt}\textbf{13.63}\hspace{1pt}/\hspace{1pt}\textbf{82.5}\hspace{1pt}/\hspace{1pt}0.01\hspace{1pt}/\hspace{1pt}\textbf{0.0037} \\
\midrule
\multirow{8}{*}{200} & HOPNet & 1 & 1.796\hspace{1pt}/\hspace{1pt}\rankfirst{66.07}\hspace{1pt}/\hspace{1pt}4.9\hspace{1pt}/\hspace{1pt}0.79\hspace{1pt}/\hspace{1pt}0.0185 & 1.703\hspace{1pt}/\hspace{1pt}\ranksecond{64.06}\hspace{1pt}/\hspace{1pt}3.9\hspace{1pt}/\hspace{1pt}0.44\hspace{1pt}/\hspace{1pt}0.0150 & 1.803\hspace{1pt}/\hspace{1pt}\rankfirst{60.23}\hspace{1pt}/\hspace{1pt}4.1\hspace{1pt}/\hspace{1pt}0.86\hspace{1pt}/\hspace{1pt}0.0182 \\
  & RigidFormer & 1 & \ranksecond{1.682}\hspace{1pt}/\hspace{1pt}73.83\hspace{1pt}/\hspace{1pt}\ranksecond{17.3}\hspace{1pt}/\hspace{1pt}\ranksecond{0.28}\hspace{1pt}/\hspace{1pt}\ranksecond{0.0024} & \ranksecond{1.358}\hspace{1pt}/\hspace{1pt}68.64\hspace{1pt}/\hspace{1pt}\ranksecond{15.5}\hspace{1pt}/\hspace{1pt}\ranksecond{0.11}\hspace{1pt}/\hspace{1pt}\ranksecond{0.0019} & \ranksecond{1.455}\hspace{1pt}/\hspace{1pt}69.47\hspace{1pt}/\hspace{1pt}\ranksecond{19.8}\hspace{1pt}/\hspace{1pt}\ranksecond{0.12}\hspace{1pt}/\hspace{1pt}\ranksecond{0.0025} \\
  & PhysiFormer & 1 & 2.635\hspace{1pt}/\hspace{1pt}82.35\hspace{1pt}/\hspace{1pt}2.2\hspace{1pt}/\hspace{1pt}2.51\hspace{1pt}/\hspace{1pt}0.5613 & 2.616\hspace{1pt}/\hspace{1pt}81.35\hspace{1pt}/\hspace{1pt}1.2\hspace{1pt}/\hspace{1pt}1.13\hspace{1pt}/\hspace{1pt}0.5081 & 2.661\hspace{1pt}/\hspace{1pt}76.21\hspace{1pt}/\hspace{1pt}1.8\hspace{1pt}/\hspace{1pt}1.81\hspace{1pt}/\hspace{1pt}0.5923 \\
  & \textbf{Ours} & 1 & \rankfirst{0.942}\hspace{1pt}/\hspace{1pt}\ranksecond{66.22}\hspace{1pt}/\hspace{1pt}\rankfirst{30.8}\hspace{1pt}/\hspace{1pt}\rankfirst{0.13}\hspace{1pt}/\hspace{1pt}\rankfirst{0.0010} & \rankfirst{0.863}\hspace{1pt}/\hspace{1pt}\rankfirst{62.99}\hspace{1pt}/\hspace{1pt}\rankfirst{25.6}\hspace{1pt}/\hspace{1pt}\rankfirst{0.04}\hspace{1pt}/\hspace{1pt}\rankfirst{0.0011} & \rankfirst{0.750}\hspace{1pt}/\hspace{1pt}\ranksecond{61.10}\hspace{1pt}/\hspace{1pt}\rankfirst{35.9}\hspace{1pt}/\hspace{1pt}\rankfirst{0.11}\hspace{1pt}/\hspace{1pt}\rankfirst{0.0009} \\
\noalign{\vskip 2pt}
\cdashline{2-6}[2pt/2pt]
\noalign{\vskip 2pt}
  & RigidFormer & 5 & 1.561\hspace{1pt}/\hspace{1pt}70.04\hspace{1pt}/\hspace{1pt}18.5\hspace{1pt}/\hspace{1pt}0.29\hspace{1pt}/\hspace{1pt}0.0150 & 1.311\hspace{1pt}/\hspace{1pt}66.16\hspace{1pt}/\hspace{1pt}16.0\hspace{1pt}/\hspace{1pt}0.13\hspace{1pt}/\hspace{1pt}0.0112 & 1.302\hspace{1pt}/\hspace{1pt}66.57\hspace{1pt}/\hspace{1pt}20.7\hspace{1pt}/\hspace{1pt}\textbf{0.15}\hspace{1pt}/\hspace{1pt}0.0172 \\
  & \textbf{Ours} & 5 & \textbf{0.844}\hspace{1pt}/\hspace{1pt}\textbf{68.74}\hspace{1pt}/\hspace{1pt}\textbf{30.7}\hspace{1pt}/\hspace{1pt}\textbf{0.22}\hspace{1pt}/\hspace{1pt}\textbf{0.0061} & \textbf{0.793}\hspace{1pt}/\hspace{1pt}\textbf{64.65}\hspace{1pt}/\hspace{1pt}\textbf{26.4}\hspace{1pt}/\hspace{1pt}\textbf{0.09}\hspace{1pt}/\hspace{1pt}\textbf{0.0065} & \textbf{0.716}\hspace{1pt}/\hspace{1pt}\textbf{64.86}\hspace{1pt}/\hspace{1pt}\textbf{34.6}\hspace{1pt}/\hspace{1pt}0.19\hspace{1pt}/\hspace{1pt}\textbf{0.0058} \\
\noalign{\vskip 2pt}
\cdashline{2-6}[2pt/2pt]
\noalign{\vskip 2pt}
  & RigidFormer & 10 & 1.375\hspace{1pt}/\hspace{1pt}\textbf{64.67}\hspace{1pt}/\hspace{1pt}19.0\hspace{1pt}/\hspace{1pt}0.32\hspace{1pt}/\hspace{1pt}0.0387 & 1.210\hspace{1pt}/\hspace{1pt}\textbf{61.20}\hspace{1pt}/\hspace{1pt}15.8\hspace{1pt}/\hspace{1pt}0.14\hspace{1pt}/\hspace{1pt}0.0302 & 1.203\hspace{1pt}/\hspace{1pt}\textbf{60.14}\hspace{1pt}/\hspace{1pt}21.1\hspace{1pt}/\hspace{1pt}\textbf{0.11}\hspace{1pt}/\hspace{1pt}0.0523 \\
  & \textbf{Ours} & 10 & \textbf{0.833}\hspace{1pt}/\hspace{1pt}69.27\hspace{1pt}/\hspace{1pt}\textbf{30.7}\hspace{1pt}/\hspace{1pt}\textbf{0.21}\hspace{1pt}/\hspace{1pt}\textbf{0.0160} & \textbf{0.787}\hspace{1pt}/\hspace{1pt}65.03\hspace{1pt}/\hspace{1pt}\textbf{26.4}\hspace{1pt}/\hspace{1pt}\textbf{0.12}\hspace{1pt}/\hspace{1pt}\textbf{0.0158} & \textbf{0.724}\hspace{1pt}/\hspace{1pt}63.96\hspace{1pt}/\hspace{1pt}\textbf{34.2}\hspace{1pt}/\hspace{1pt}0.24\hspace{1pt}/\hspace{1pt}\textbf{0.0139} \\
\midrule
\multirow{8}{*}{300} & HOPNet & 1 & 2.634\hspace{1pt}/\hspace{1pt}\rankfirst{99.82}\hspace{1pt}/\hspace{1pt}2.6\hspace{1pt}/\hspace{1pt}1.18\hspace{1pt}/\hspace{1pt}0.0214 & 2.460\hspace{1pt}/\hspace{1pt}107.47\hspace{1pt}/\hspace{1pt}2.0\hspace{1pt}/\hspace{1pt}0.63\hspace{1pt}/\hspace{1pt}0.0147 & 2.593\hspace{1pt}/\hspace{1pt}\rankfirst{105.39}\hspace{1pt}/\hspace{1pt}1.9\hspace{1pt}/\hspace{1pt}1.15\hspace{1pt}/\hspace{1pt}0.0227 \\
  & RigidFormer & 1 & \ranksecond{2.600}\hspace{1pt}/\hspace{1pt}109.23\hspace{1pt}/\hspace{1pt}\ranksecond{8.3}\hspace{1pt}/\hspace{1pt}\ranksecond{0.74}\hspace{1pt}/\hspace{1pt}\ranksecond{0.0009} & \ranksecond{2.183}\hspace{1pt}/\hspace{1pt}\rankfirst{105.24}\hspace{1pt}/\hspace{1pt}\ranksecond{7.2}\hspace{1pt}/\hspace{1pt}\ranksecond{0.49}\hspace{1pt}/\hspace{1pt}\rankfirst{0.0007} & \ranksecond{2.347}\hspace{1pt}/\hspace{1pt}109.14\hspace{1pt}/\hspace{1pt}\ranksecond{8.8}\hspace{1pt}/\hspace{1pt}\ranksecond{0.43}\hspace{1pt}/\hspace{1pt}\ranksecond{0.0009} \\
  & PhysiFormer & 1 & 3.626\hspace{1pt}/\hspace{1pt}109.83\hspace{1pt}/\hspace{1pt}1.3\hspace{1pt}/\hspace{1pt}1.62\hspace{1pt}/\hspace{1pt}0.8221 & 3.650\hspace{1pt}/\hspace{1pt}115.72\hspace{1pt}/\hspace{1pt}0.5\hspace{1pt}/\hspace{1pt}0.86\hspace{1pt}/\hspace{1pt}0.7864 & 3.682\hspace{1pt}/\hspace{1pt}113.86\hspace{1pt}/\hspace{1pt}0.7\hspace{1pt}/\hspace{1pt}1.38\hspace{1pt}/\hspace{1pt}0.8578 \\
  & \textbf{Ours} & 1 & \rankfirst{1.784}\hspace{1pt}/\hspace{1pt}\ranksecond{105.63}\hspace{1pt}/\hspace{1pt}\rankfirst{10.2}\hspace{1pt}/\hspace{1pt}\rankfirst{0.12}\hspace{1pt}/\hspace{1pt}\rankfirst{0.0008} & \rankfirst{1.704}\hspace{1pt}/\hspace{1pt}\ranksecond{106.83}\hspace{1pt}/\hspace{1pt}\rankfirst{7.8}\hspace{1pt}/\hspace{1pt}\rankfirst{0.06}\hspace{1pt}/\hspace{1pt}\ranksecond{0.0008} & \rankfirst{1.518}\hspace{1pt}/\hspace{1pt}\ranksecond{108.39}\hspace{1pt}/\hspace{1pt}\rankfirst{10.2}\hspace{1pt}/\hspace{1pt}\rankfirst{0.11}\hspace{1pt}/\hspace{1pt}\rankfirst{0.0008} \\
\noalign{\vskip 2pt}
\cdashline{2-6}[2pt/2pt]
\noalign{\vskip 2pt}
  & RigidFormer & 5 & 2.447\hspace{1pt}/\hspace{1pt}\textbf{102.63}\hspace{1pt}/\hspace{1pt}\textbf{8.6}\hspace{1pt}/\hspace{1pt}0.74\hspace{1pt}/\hspace{1pt}0.0063 & 2.152\hspace{1pt}/\hspace{1pt}\textbf{102.62}\hspace{1pt}/\hspace{1pt}\textbf{7.1}\hspace{1pt}/\hspace{1pt}0.35\hspace{1pt}/\hspace{1pt}0.0062 & 2.137\hspace{1pt}/\hspace{1pt}\textbf{107.09}\hspace{1pt}/\hspace{1pt}\textbf{9.0}\hspace{1pt}/\hspace{1pt}0.43\hspace{1pt}/\hspace{1pt}0.0061 \\
  & \textbf{Ours} & 5 & \textbf{1.674}\hspace{1pt}/\hspace{1pt}113.89\hspace{1pt}/\hspace{1pt}8.3\hspace{1pt}/\hspace{1pt}\textbf{0.33}\hspace{1pt}/\hspace{1pt}\textbf{0.0043} & \textbf{1.651}\hspace{1pt}/\hspace{1pt}110.91\hspace{1pt}/\hspace{1pt}7.0\hspace{1pt}/\hspace{1pt}\textbf{0.16}\hspace{1pt}/\hspace{1pt}\textbf{0.0046} & \textbf{1.548}\hspace{1pt}/\hspace{1pt}118.40\hspace{1pt}/\hspace{1pt}7.2\hspace{1pt}/\hspace{1pt}\textbf{0.31}\hspace{1pt}/\hspace{1pt}\textbf{0.0056} \\
\noalign{\vskip 2pt}
\cdashline{2-6}[2pt/2pt]
\noalign{\vskip 2pt}
  & RigidFormer & 10 & 2.233\hspace{1pt}/\hspace{1pt}\textbf{99.54}\hspace{1pt}/\hspace{1pt}\textbf{8.8}\hspace{1pt}/\hspace{1pt}0.74\hspace{1pt}/\hspace{1pt}0.0164 & 2.027\hspace{1pt}/\hspace{1pt}\textbf{99.08}\hspace{1pt}/\hspace{1pt}6.8\hspace{1pt}/\hspace{1pt}0.34\hspace{1pt}/\hspace{1pt}0.0134 & 2.053\hspace{1pt}/\hspace{1pt}\textbf{104.00}\hspace{1pt}/\hspace{1pt}\textbf{9.0}\hspace{1pt}/\hspace{1pt}\textbf{0.16}\hspace{1pt}/\hspace{1pt}0.0194 \\
  & \textbf{Ours} & 10 & \textbf{1.637}\hspace{1pt}/\hspace{1pt}115.45\hspace{1pt}/\hspace{1pt}8.7\hspace{1pt}/\hspace{1pt}\textbf{0.34}\hspace{1pt}/\hspace{1pt}\textbf{0.0086} & \textbf{1.608}\hspace{1pt}/\hspace{1pt}111.92\hspace{1pt}/\hspace{1pt}\textbf{7.1}\hspace{1pt}/\hspace{1pt}\textbf{0.21}\hspace{1pt}/\hspace{1pt}\textbf{0.0078} & \textbf{1.550}\hspace{1pt}/\hspace{1pt}119.48\hspace{1pt}/\hspace{1pt}7.2\hspace{1pt}/\hspace{1pt}0.31\hspace{1pt}/\hspace{1pt}\textbf{0.0107} \\
\bottomrule
\end{tabular*}
\endgroup
\end{table*}

\begin{table*}[!t]
\centering
\caption{\textbf{Pair-trained comparison on Pair across simulation time steps.} Each cell reports position RMSE (m) $\downarrow$ / orientation RMSE ($^\circ$) $\downarrow$ / vIoU (\%) $\uparrow$ / penetration (\%) $\downarrow$ / momentum error $\downarrow$. 
Best results are bolded; at $s=1$, second-best results are underlined. 
}
\label{tab:main-pair}
\vspace{-4pt}
\begingroup\fontsize{8}{9.5}\selectfont
\setlength{\tabcolsep}{4pt}\renewcommand{\arraystretch}{1.03}
\begin{tabular*}{\textwidth}{@{\extracolsep{\fill}}lcccc@{}}
\toprule
\textbf{Method} & $\boldsymbol{s}$ & \textbf{100} & \textbf{200} & \textbf{300} \\
\midrule
HOPNet & 1 & 0.334 / 28.39 / 40.5 / 4.65 / 0.0062 & 1.156 / \ranksecond{83.92} / 9.5 / 15.72 / 0.0030 & 1.877 / 103.60 / 3.6 / 12.09 / \rankfirst{0.0001} \\
RigidFormer & 1 & \ranksecond{0.201} / \rankfirst{18.05} / \ranksecond{48.0} / \ranksecond{0.11} / \ranksecond{0.0035} & \rankfirst{0.536} / \rankfirst{70.97} / \rankfirst{21.2} / \ranksecond{0.82} / \ranksecond{0.0027} & \rankfirst{0.971} / \rankfirst{97.60} / \rankfirst{11.2} / \ranksecond{1.21} / 0.0010 \\
PhysiFormer & 1 & 0.478 / 33.01 / 26.2 / 1.67 / 0.3417 & 0.925 / 98.09 / 11.7 / 4.29 / 0.3669 & 1.425 / 119.06 / 5.8 / 4.49 / 0.6470 \\
\textbf{Ours} & 1 & \rankfirst{0.176} / \ranksecond{27.89} / \rankfirst{56.0} / \rankfirst{0.00} / \rankfirst{0.0021} & \ranksecond{0.633} / 84.96 / \ranksecond{18.8} / \rankfirst{0.02} / \rankfirst{0.0008} & \ranksecond{1.052} / \ranksecond{102.97} / \ranksecond{10.6} / \rankfirst{0.01} / \ranksecond{0.0006} \\
\midrule
RigidFormer & 5 & 0.167 / \textbf{17.26} / 52.4 / 0.05 / 0.0133 & \textbf{0.461} / \textbf{68.50} / \textbf{24.2} / 0.29 / 0.0111 & \textbf{0.935} / \textbf{92.77} / \textbf{12.5} / 0.51 / 0.0070 \\
\textbf{Ours} & 5 & \textbf{0.155} / 27.91 / \textbf{57.4} / \textbf{0.00} / \textbf{0.0103} & 0.588 / 85.72 / 19.4 / \textbf{0.05} / \textbf{0.0047} & 0.999 / 107.40 / 10.6 / \textbf{0.01} / \textbf{0.0035} \\
\midrule
RigidFormer & 10 & \textbf{0.154} / \textbf{17.44} / 54.7 / 0.05 / 0.0262 & \textbf{0.470} / \textbf{68.07} / \textbf{24.1} / 0.11 / 0.0224 & \textbf{0.934} / \textbf{93.36} / \textbf{12.8} / 0.20 / 0.0099 \\
\textbf{Ours} & 10 & 0.156 / 27.96 / \textbf{57.4} / \textbf{0.00} / \textbf{0.0208} & 0.607 / 85.22 / 18.6 / \textbf{0.02} / \textbf{0.0113} & 1.010 / 108.69 / 10.4 / \textbf{0.00} / \textbf{0.0039} \\
\bottomrule
\end{tabular*}
\endgroup
\end{table*}

\begin{figure*}[!t]
  \centering
\includegraphics[width=\textwidth]{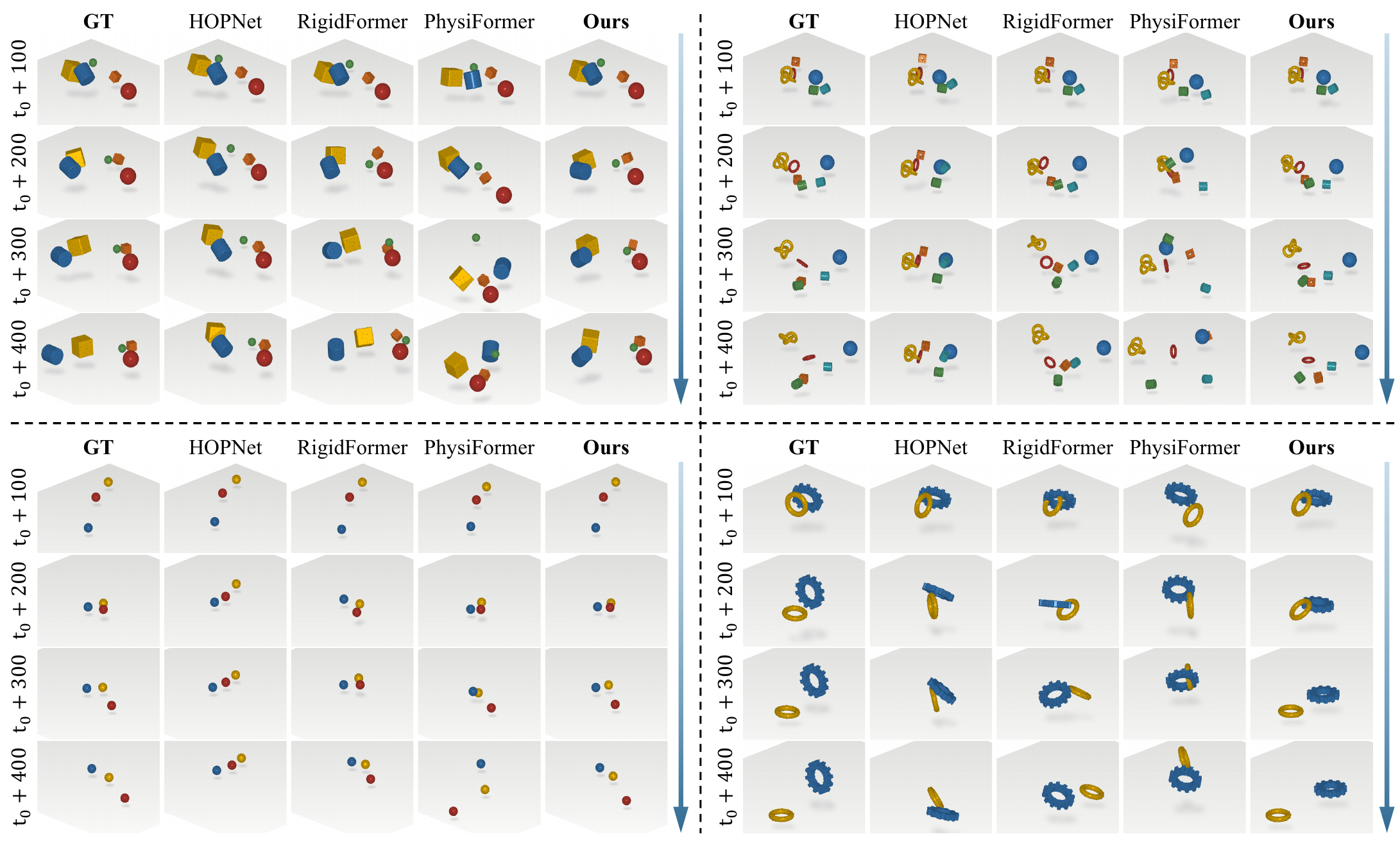}
\vspace{-20pt}
  \caption{\textbf{Comparison on MOVi-A, MOVi-B, MOVi-S, and Pair.} All methods are trained on \textit{Pair}.}
  \vspace{-5pt}
  \label{fig:rollout-comparison}
\end{figure*}

\begin{figure*}[!t]
  \centering
  \includegraphics[width=\textwidth]{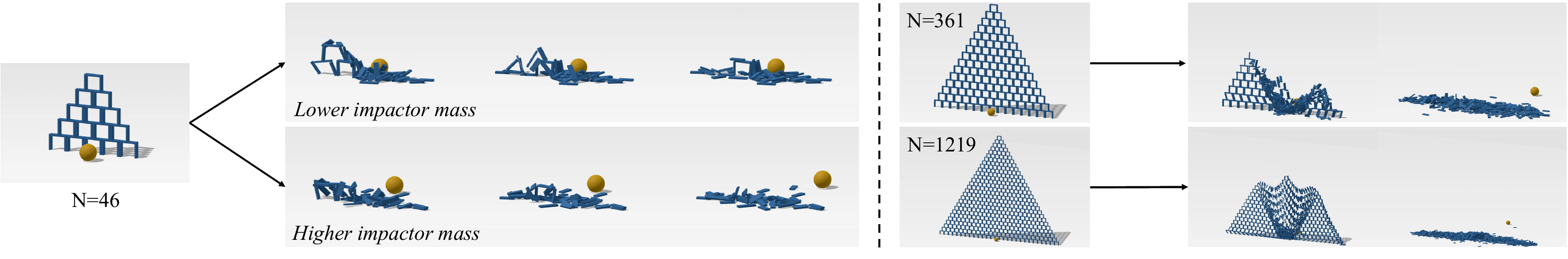}
  \vspace{-20pt}
  \caption{\textbf{Extreme out-of-distribution generalization.} \textbf{Left:} our model captures how different impactor masses affect multi-object dynamics. \textbf{Right:} our model scales to larger numbers of objects (N=361 and N=1219) with a faster impactor.}
  \label{fig:extreme-ood}
\end{figure*}

\section{Experiments}
\label{sec:exp}
\subsection{Experimental Setup}
\label{sec:exp-setup}\label{sec:exp-datasets}\label{sec:exp-metrics}

\noindent\textbf{Datasets.}
To learn self dynamics and pairwise contact dynamics separately, we generate two datasets from MOVi-B assets using Kubric~\citep{greff2022kubric} with PyBullet~\citep{coumans2016pybullet} as the physics engine.
\textit{Single} contains single-object motion, whereas \textit{Pair} contains two-object interactions.
We also use MOVi-A, MOVi-B, and MOVi-S, which contain multi-object scenes, following the dataset splits used by HOPNet~\citep{hopnet2025}.

\noindent\textbf{Evaluation Settings.}
To evaluate generalization from two-object interactions to multi-object scenes, we train the pairwise contact model on \textit{Pair} and evaluate on MOVi-A, MOVi-B, and MOVi-S without additional training.
We also train and evaluate the contact model on each MOVi dataset, with results in Appendix~\ref{app:additional-results}.
In both settings, the self-dynamics model is pretrained on \textit{Single} and frozen.
We compare with HOPNet~\citep{hopnet2025}, RigidFormer~\citep{rigidformer2026}, and PhysiFormer~\citep{physiformer2026} using identical training and test splits.
We evaluate autoregressive predictions at simulation timesteps $\Delta t_s=s\delta t$, where $s\in\{1,5,10\}$ and $\delta t\approx0.00417\,\mathrm{s}$ is the frame interval.
For each timestep, we generate an independent rollout and evaluate at frames 100, 200, and 300, covering more object interactions.

\noindent\textbf{Metrics.}
We evaluate geometry accuracy using position RMSE (m), orientation RMSE ($^\circ$)~\citep{hopnet2025,rigidformer2026}, and volumetric IoU (vIoU, \%)~\citep{wang2025physctrl}.
Since physically plausible generated trajectories may differ from ground-truth, we additionally evaluate physical plausibility using penetration (\%) and normalized momentum error, both averaged within each evaluation interval.
More details are provided in Appendix~\ref{app:evaluation-protocol}.

\subsection{Comparisons}
\label{sec:exp-comparison}

\noindent\textbf{Geometry Accuracy.}
Tables~\ref{tab:main-combined} and~\ref{tab:main-pair} evaluate whether dynamics learned from two-object interactions can generalize to multi-object scenes.
At $s=1$, \methodname{} achieves the lowest position RMSE and highest vIoU across all three MOVi datasets, without additional training.
On \textit{Pair} itself (Table~\ref{tab:main-pair}), \methodname{} achieves the lowest position RMSE and the highest vIoU at frame 100.
When the same trained models are evaluated on MOVi scenes containing more than two objects, its margin over the baselines widens, demonstrating its ability to compose learned dynamics and generalize to more complex multi-object interactions.

\noindent\textbf{Physical Plausibility.}
Since the self-dynamics model is generative (Sec.~\ref{sec:self}), a predicted trajectory may differ from the ground truth while remaining physically plausible; we further report physical plausibility alongside geometry accuracy.
At $s=1$, \methodname{} achieves the lowest penetration on \textit{Pair} and MOVi datasets, together with lower momentum error than the baselines.

\afterpage{
\begin{table*}[!t]
\centering
\vspace{-10pt}
\caption{\textbf{Ablations of self and pairwise dynamics at $s=10$.} Each cell reports position RMSE (m) $\downarrow$ / orientation RMSE ($^\circ$) $\downarrow$ / vIoU (\%) $\uparrow$ at frames 100 and 200. Best and second-best results are bolded and underlined, respectively.} 
\label{tab:ablation-main}
\vspace{-5pt}
\begingroup\fontsize{8.5}{10}\selectfont
\renewcommand{\mainTriple}[3]{##1\hspace{1pt}/\hspace{1pt}##2\hspace{1pt}/\hspace{1pt}##3}
\setlength{\tabcolsep}{2pt}\renewcommand{\arraystretch}{1.08}
\begin{minipage}[t]{0.495\textwidth}
\centering
\begin{tabular*}{\linewidth}{@{\extracolsep{\fill}}lcc@{}}
\toprule
\textbf{(a)~\textit{Self}} & \textbf{100} & \textbf{200} \\
\midrule
w/o Anchor--Kabsch & \mainTriple{0.003}{0.19}{97.0} & \mainTriple{0.078}{13.65}{54.4} \\
w/o $\omega$ & \mainTriple{0.003}{0.11}{98.1} & \mainTriple{\ranksecond{0.065}}{\ranksecond{13.30}}{\ranksecond{57.4}} \\
w/o $\mathcal{L}_{\mathrm{cons}}$ & \mainTriple{\ranksecond{0.002}}{0.10}{\ranksecond{98.6}} & \mainTriple{0.143}{19.93}{43.1} \\
w/o $\mathcal{L}_{R}$ & \mainTriple{\rankfirst{0.001}}{\ranksecond{0.09}}{\rankfirst{99.5}} & \mainTriple{0.120}{17.70}{47.7} \\
w/o $\mathcal{L}_{\omega}$ & \mainTriple{\ranksecond{0.002}}{\ranksecond{0.09}}{98.5} & \mainTriple{0.088}{16.97}{53.2} \\
\textbf{Ours} & \mainTriple{\ranksecond{0.002}}{\rankfirst{0.07}}{\ranksecond{98.6}} & \mainTriple{\rankfirst{0.064}}{\rankfirst{12.64}}{\rankfirst{58.4}} \\
\bottomrule
\end{tabular*}
\end{minipage}\hfill
\begin{minipage}[t]{0.495\textwidth}
\centering
\begin{tabular*}{\linewidth}{@{\extracolsep{\fill}}lcc@{}}
\toprule
\textbf{(b)~\textit{Pair}} & \textbf{100} & \textbf{200} \\
\midrule
w/o $g_\phi$ & \mainTriple{0.497}{\ranksecond{25.53}}{38.9} & \mainTriple{2.208}{\ranksecond{79.75}}{9.9} \\
w/o $\gamma_{ij}$ & \mainTriple{0.356}{25.98}{35.0} & \mainTriple{0.813}{80.95}{10.6} \\
w/o $\Delta\omega_o^{ij}$ & \mainTriple{0.170}{\ranksecond{25.53}}{39.2} & \mainTriple{\ranksecond{0.643}}{\ranksecond{79.75}}{11.0} \\
w/o $\mathcal{L}_{\mathrm{gate}}$ & \mainTriple{0.178}{25.73}{38.3} & \mainTriple{0.656}{81.81}{10.4} \\
w/o collision-aware revision & \mainTriple{\ranksecond{0.167}}{\rankfirst{25.49}}{\ranksecond{54.9}} & \mainTriple{0.648}{\rankfirst{79.59}}{\ranksecond{16.5}} \\
\textbf{Ours} & \mainTriple{\rankfirst{0.156}}{27.96}{\rankfirst{57.4}} & \mainTriple{\rankfirst{0.607}}{85.22}{\rankfirst{18.6}} \\
\bottomrule
\end{tabular*}
\end{minipage}
\endgroup
\vspace{-3pt}
\end{table*}
}

\noindent\textbf{Different Simulation Timesteps.}
Tables~\ref{tab:main-pair} and~\ref{tab:main-b-long} further evaluate the learned dynamics at larger simulation timesteps.
Our model maintains similar position accuracy and vIoU across timestep sizes, supporting the use of timestep conditioning and temporally scaled motion residuals to accommodate different prediction intervals.
On the MOVi datasets, it retains lower position RMSE and momentum error than RigidFormer at both $s=5$ and $s=10$, with higher vIoU over the earlier part of the rollout.
On \textit{Pair}, it also consistently reduces penetration and momentum error.
At later frames, rotation error accumulates and vIoU becomes comparable to that of RigidFormer, while our position error remains lower.

\noindent\textbf{Qualitative Results and Larger Scenes.}
Figure~\ref{fig:rollout-comparison} compares predicted motion on \textit{Pair} and the three MOVi datasets, with additional examples in Appendix~\ref{app:additional-results}.
Figure~\ref{fig:extreme-ood} further demonstrates zero-shot generalization to a sphere striking stacked structures assembled from rigid bricks.
Our model captures different collision responses as the impactor mass varies and simulates larger structures under faster impacts.
These scenes contain up to 1,219 objects and use the same learned models without additional training, demonstrating compositional generalization far beyond the object counts encountered during training.

\subsection{Ablations}
\label{sec:exp-abl}
For ablations, we evaluate individual components on \textit{Single} and \textit{Pair} at $s=10$, reporting results at frames 100 and 200.

\noindent\textbf{Self Dynamics.}
The full model achieves the best geometry accuracy at the later frame in Table~\ref{tab:ablation-main}~(a).
Anchor-based rigid motion prediction, explicit angular velocity, and rotation supervision improve accuracy over longer rollouts.
Removing the consistency loss causes the largest degradation, highlighting the importance of consistent rotations from point positions and angular velocity during autoregressive simulation.
Additional anchor-count and history-length ablations are provided in Appendix~\ref{app:additional-results}.

\noindent\textbf{Pairwise Contact.}
The full model achieves the lowest position RMSE and highest vIoU at both frames in Table~\ref{tab:ablation-main}~(b).
Removing pairwise contact responses causes the largest increase in position error, especially at the later frame, confirming their importance for subsequent object motion.
Without the contact gate, a contact response is applied to every detected pair, including pairs that should not interact: position RMSE at frame 100 more than doubles and vIoU falls from 57.4 to 35.0.
Without collision-aware revision, the learned gate alone decides which pairs interact within a step, and position error increases and vIoU decreases at both frames.
Without the angular-velocity residual, a contact response changes positions but not angular velocity; without gate supervision, the gate is learned only through the other losses. In both cases, vIoU at frame 100 drops below 40.

\section{Conclusion}
\label{sec:sum}

We presented \methodname, a compositional neural point-cloud simulator that learns timestep-conditioned self-dynamics and pairwise contact dynamics from single-object and two-object trajectories, respectively.
Collision detection guides learned contact responses to revise self-predicted states, while sequential composition accounts for dependencies between contacts during multi-object inference.
The same learned dynamics support simulation at different timesteps.
Experiments demonstrate improved multi-object simulation accuracy and physical plausibility on MOVi, together with zero-shot generalization to scenes containing up to 1,219 objects without additional training.

\noindent\textbf{Limitations and Future Work.}
The current formulation is limited to rigid bodies and remains susceptible to rotational drift and interaction-order effects under simultaneous contacts. Future work will improve coupled-contact modeling and extend the framework to non-rigid dynamics containing deformations.

\clearpage

{
    \small
    \bibliographystyle{ieeenat_fullname}
    \bibliography{main}
}

\newpage
\appendix
\setcounter{table}{0}
\renewcommand{\thetable}{\Alph{table}}
\setcounter{figure}{0}
\renewcommand{\thefigure}{\Alph{figure}}
\makeatletter
\@ifundefined{theHtable}{\newcommand{\theHtable}{supp.\Alph{table}}}{\renewcommand{\theHtable}{supp.\Alph{table}}}
\@ifundefined{theHfigure}{\newcommand{\theHfigure}{supp.\Alph{figure}}}{\renewcommand{\theHfigure}{supp.\Alph{figure}}}
\makeatother
\twocolumn[\begin{center}
    {\Large\bfseries \methodname: Learning Self and Pairwise Contact Dynamics for Compositional Multi-Object Simulation\par}    \vspace{0.6em}    {\large Supplementary Material\par}
\end{center}
\vspace{1em}]

\section{Appendix}

\subsection{Additional Experimental Results}
\label{app:additional-results}

\begin{figure*}[!tp]
  \centering
  \includegraphics[width=\textwidth,height=0.41\textheight,keepaspectratio]{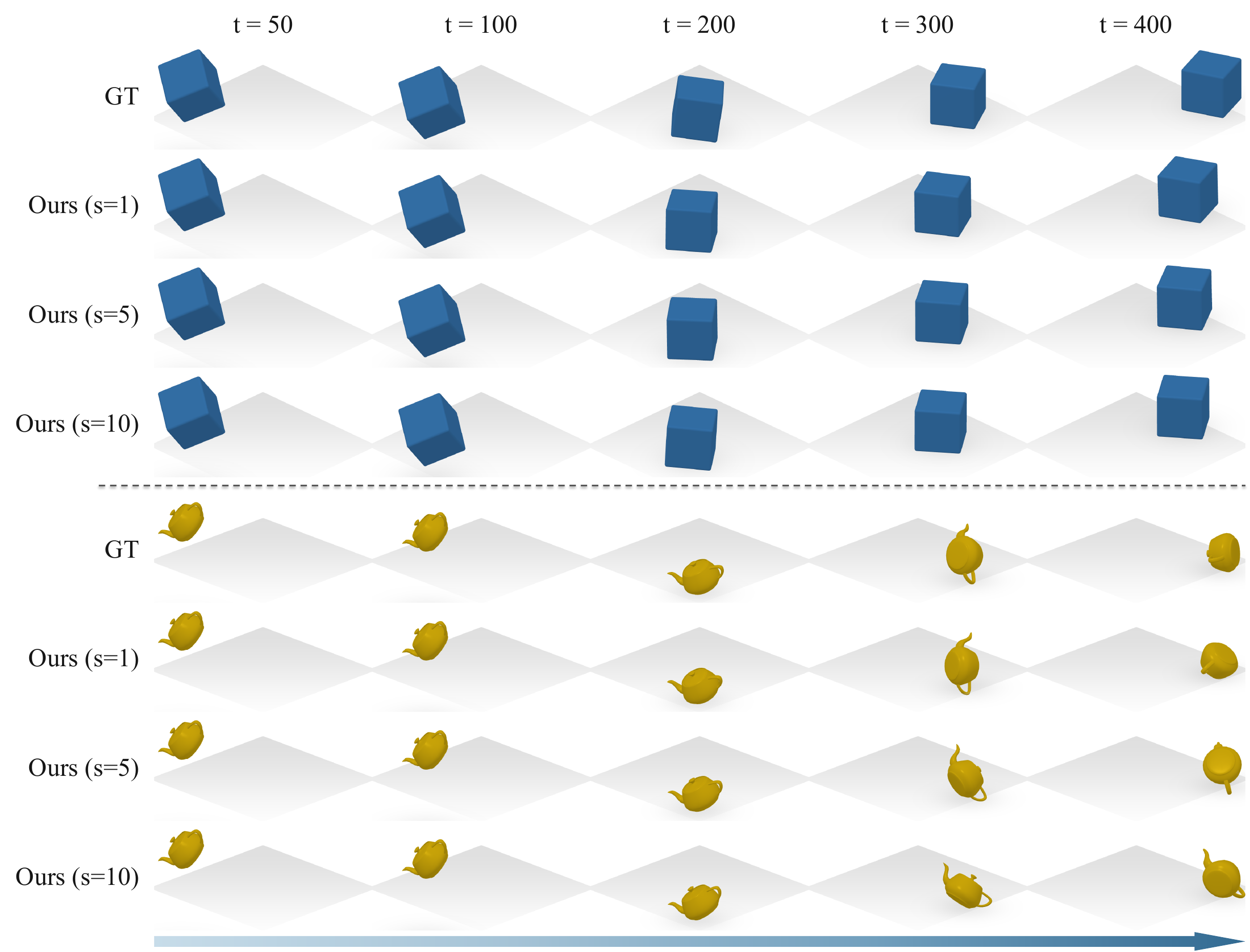}
  \vspace{-10pt}
  \caption{\textbf{Self-trained qualitative results on \textit{Single}.} Two scenes are shown at $s=1$, $5$, and $10$, with columns aligned at the same frames to compare motion across simulation timesteps.}
  \label{fig:supp-qual-self}
\end{figure*}

\begin{figure*}[!tp]
  \centering
  \includegraphics[width=\textwidth,height=0.5\textheight,keepaspectratio]{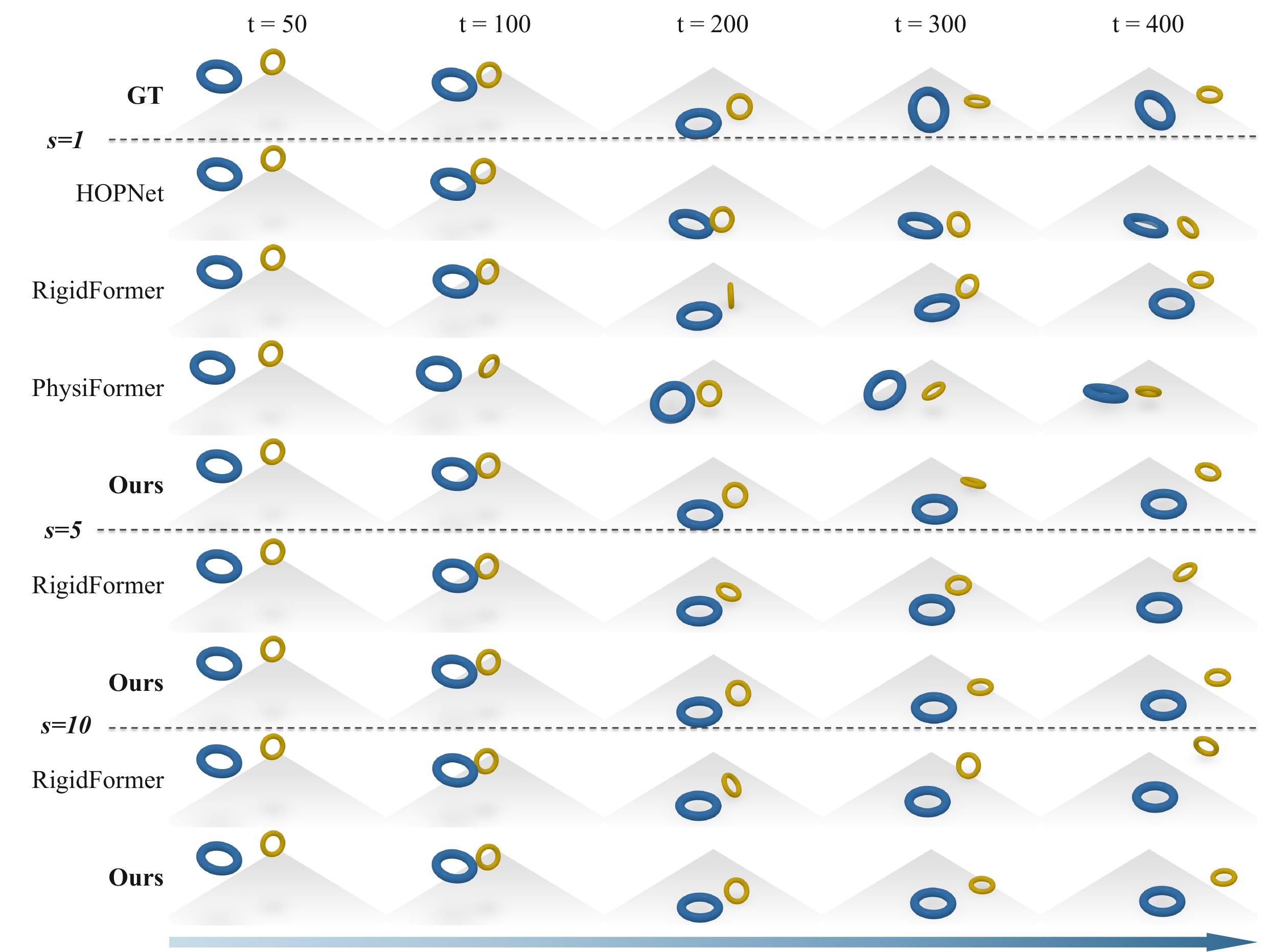}
  \vspace{-10pt}
  \caption{\textbf{Pair-trained qualitative results on \textit{Pair}.} We compare HOPNet, RigidFormer, PhysiFormer, and \methodname{} at $s=1$, and RigidFormer and \methodname{} at $s=5$ and $s=10$. Columns show the same frames across methods and timesteps.}
  \label{fig:supp-qual-pair}
\end{figure*}

\begin{figure*}[p]
  \centering
  \captionsetup{skip=4pt}
  \includegraphics[width=\textwidth,height=\dimexpr\textheight-38pt\relax,keepaspectratio]{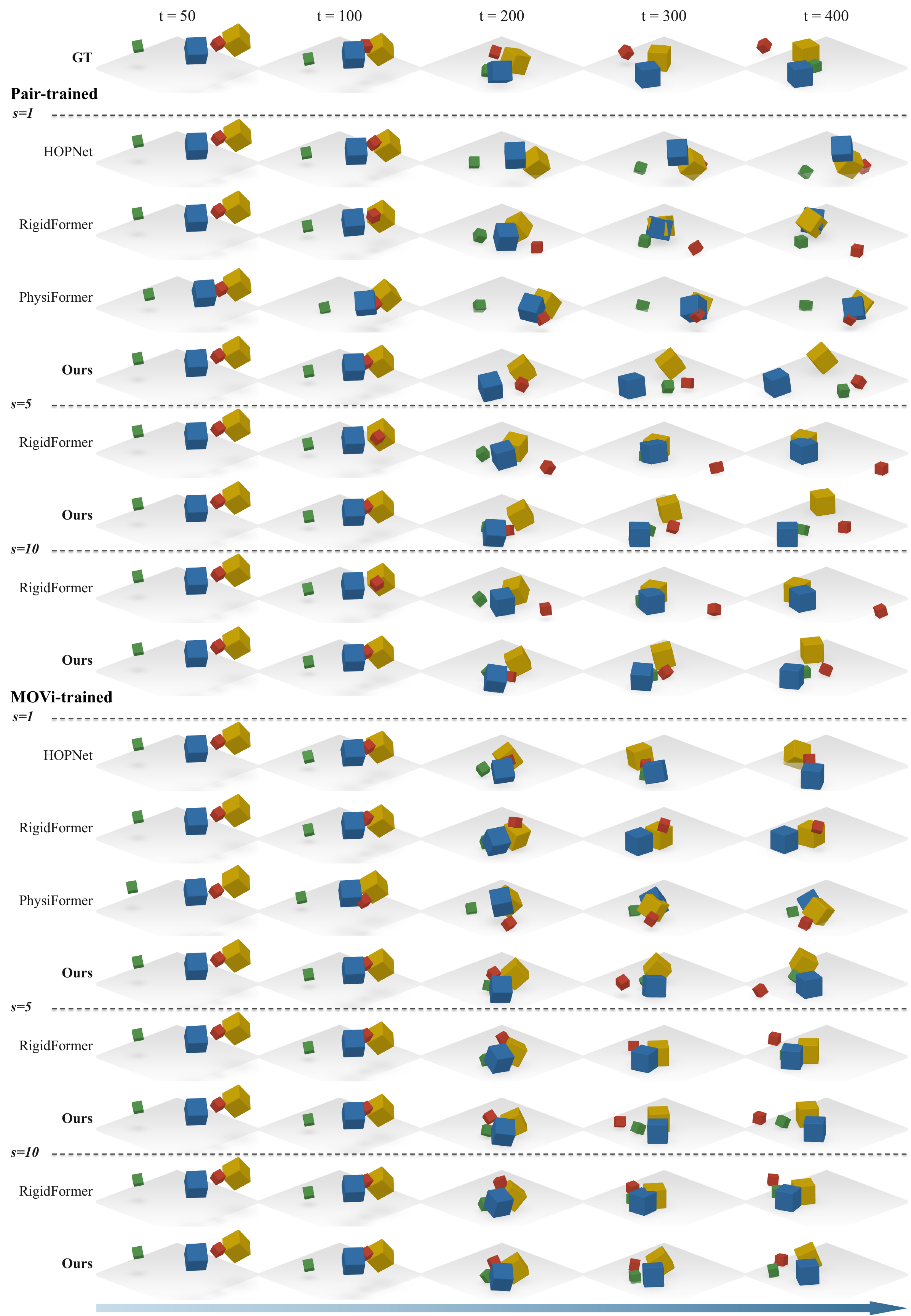}
  
  \caption{\textbf{Pair-trained and MOVi-trained qualitative results on MOVi-A.} We compare HOPNet, RigidFormer, PhysiFormer, and \methodname{} at $s=1$, and RigidFormer and \methodname{} at $s=5$ and $s=10$. The top row shows ground truth. Columns show the same frames across methods and training settings.}
  \label{fig:supp-qual-movia}
\end{figure*}

\begin{figure*}[p]
  \centering
  \captionsetup{skip=4pt}
  \includegraphics[width=\textwidth,height=\dimexpr\textheight-38pt\relax,keepaspectratio]{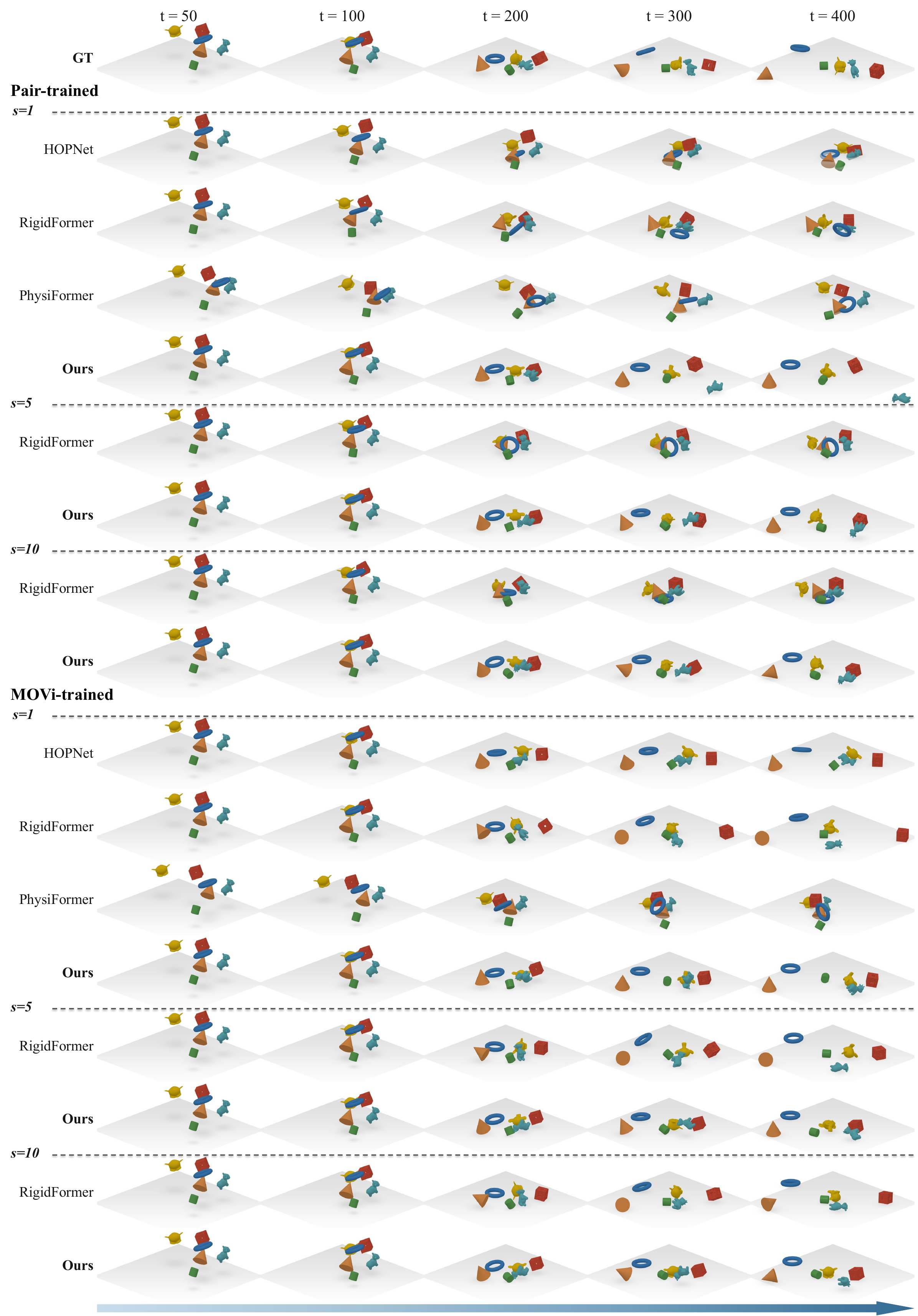}
  \caption{\textbf{Pair-trained and MOVi-trained qualitative results on MOVi-B.} We compare HOPNet, RigidFormer, PhysiFormer, and \methodname{} at $s=1$, and RigidFormer and \methodname{} at $s=5$ and $s=10$. The top row shows ground truth. Columns show the same frames across methods and training settings.}
  \label{fig:supp-qual-movib}
\end{figure*}

\begin{figure*}[p]
  \centering
  \captionsetup{skip=4pt}
  \includegraphics[width=\textwidth,height=\dimexpr\textheight-38pt\relax,keepaspectratio]{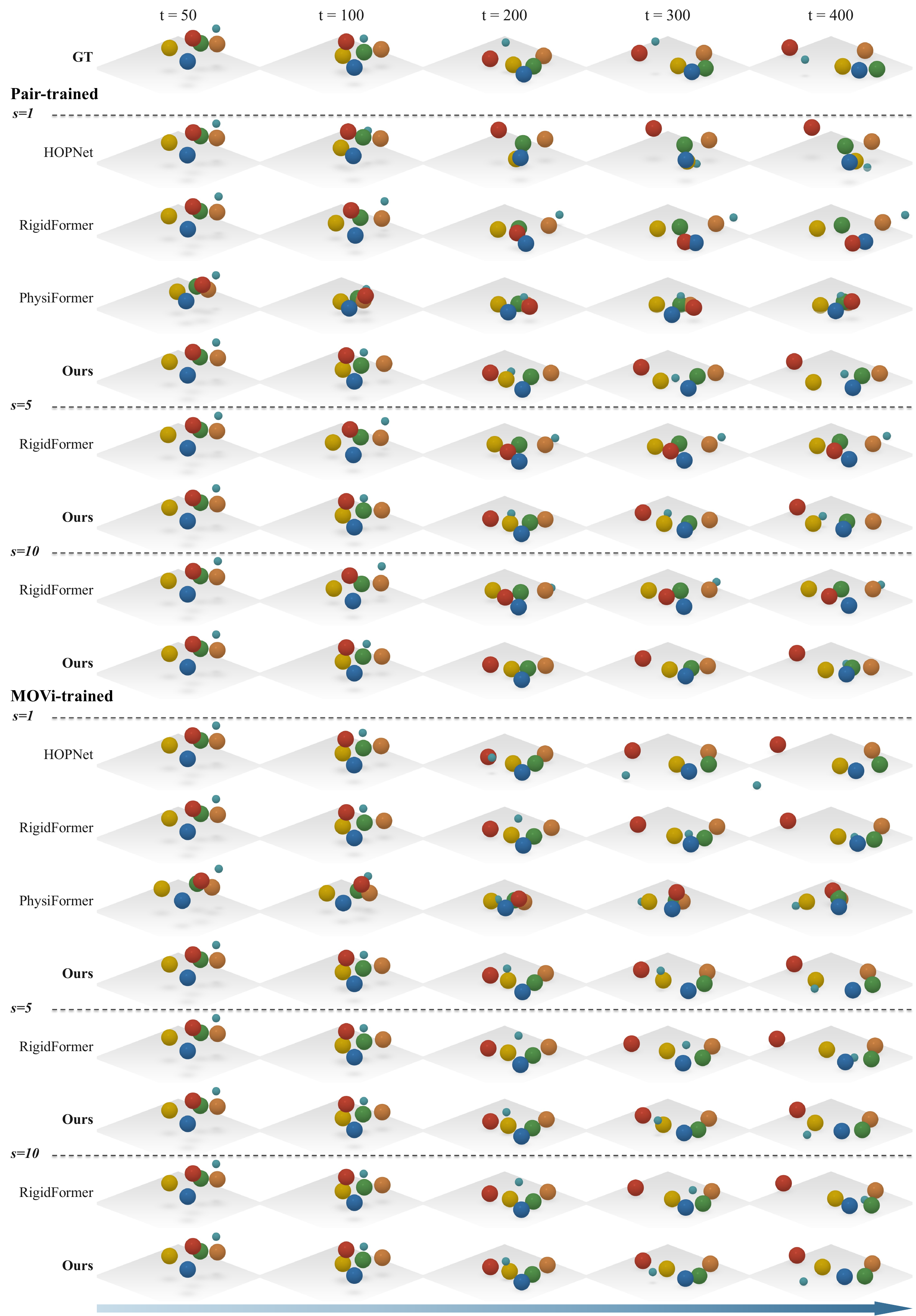}
  \caption{\textbf{Pair-trained and MOVi-trained qualitative results on MOVi-S.} We compare HOPNet, RigidFormer, PhysiFormer, and \methodname{} at $s=1$, and RigidFormer and \methodname{} at $s=5$ and $s=10$. The top row shows ground truth. Columns show the same frames across methods and training settings.}
  \label{fig:supp-qual-movis}
\end{figure*}

\noindent\textbf{More Qualitative Results.}
Video results are available on the \href{https://zhuomanliu.github.io/PhysDuo}{project page}.
Figures~\ref{fig:supp-qual-self} and~\ref{fig:supp-qual-pair} show self-trained results on \textit{Single} and pair-trained comparisons on \textit{Pair}. These examples show individual motion under gravity and floor contact, and changes in translation and rotation due to object contact. Figures~\ref{fig:supp-qual-movia}--\ref{fig:supp-qual-movis} compare pair-trained and MOVi-trained methods on MOVi-A, MOVi-B, and MOVi-S. Across these scenes, \methodname{} captures contact responses among objects of different shapes, with similar overall motion at $s=1$, $5$, and $10$. Using $s=10$ covers the same simulated duration with one tenth as many rollout steps as $s=1$. In particular, the pair-trained results demonstrate that our model can simulate multi-object interactions using dynamics learned from single-object and two-object data.

\noindent\textbf{Additional Ablation Results.}
Table~\ref{tab:ablation-single} extends the self-dynamics ablation in Table~\ref{tab:ablation-main}~(a) to longer rollouts on \textit{Single}. Here, \emph{w/o Anchor--Kabsch} removes Kabsch alignment, while \emph{w/o anchors} retains point-wise tokens without anchor aggregation. The choice of history length matters most later in the rollout. A longer history gives a small initial gain in vIoU, but its position error grows faster than that of the full model. Shortening the history or doubling the number of anchors also reduces overlap at later frames. A similar pattern emerges for rotation supervision. Removing the rotation loss gives the highest initial vIoU but leads to larger orientation errors over longer rollouts. By the final frame, the full model achieves the lowest position and orientation RMSE and the highest vIoU among all variants.

\noindent\textbf{Pair-Trained Comparisons.}
Table~\ref{tab:app-extra-movi-s1} compares pair-trained models early and late in the rollout. At the early frame with $s=1$, \methodname{} achieves the highest vIoU and lowest momentum error on \textit{Pair} and all three MOVi datasets. By the final frame, overlap with the ground truth is low for all methods on MOVi. Across all tested timesteps, our pair-trained model still achieves the lowest position RMSE at this frame and the lowest penetration over the final interval on each MOVi dataset.

\begin{table*}[!t]
\centering
\caption{\textbf{Complete self-dynamics ablation on \textit{Single} at $s=10$.} Each cell reports position RMSE (m) $\downarrow$ / orientation RMSE ($^\circ$) $\downarrow$ / vIoU (\%) $\uparrow$ at the indicated raw-frame horizon. We use $K=4$ anchors and a history of $H=8$ frames in the full model. Each row shows the change from this setting. Best and second-best results are bolded and underlined, respectively.}
\label{tab:ablation-single}
\begingroup\fontsize{8}{9.2}\selectfont
\setlength{\tabcolsep}{1.5pt}\renewcommand{\arraystretch}{1.08}
\begin{tabular*}{\textwidth}{@{\extracolsep{\fill}}p{0.24\textwidth}rrrr@{}}
\toprule
\textbf{Variant} & \textbf{100} & \textbf{200} & \textbf{300} & \textbf{400} \\
\midrule
w/o Anchor--Kabsch & \expTriple{0.003}{0.19}{97.0} & \expTriple{0.078}{13.65}{54.4} & \expTriple{0.260}{46.87}{24.3} & \expTriple{0.393}{\ranksecond{68.97}}{16.7} \\
w/o anchors & \expTriple{\ranksecond{0.002}}{\rankfirst{0.07}}{98.2} & \expTriple{0.202}{20.40}{34.4} & \expTriple{0.410}{72.20}{15.8} & \expTriple{0.599}{101.11}{10.9} \\
$K=8$ & \expTriple{\ranksecond{0.002}}{0.10}{97.9} & \expTriple{0.141}{16.57}{43.8} & \expTriple{0.420}{61.14}{15.7} & \expTriple{0.666}{85.92}{9.6} \\
$H=2$ & \expTriple{\ranksecond{0.002}}{0.11}{98.5} & \expTriple{0.150}{18.83}{41.5} & \expTriple{0.395}{68.32}{15.4} & \expTriple{0.603}{94.20}{9.9} \\
$H=4$ & \expTriple{0.003}{0.14}{98.2} & \expTriple{0.143}{18.51}{42.8} & \expTriple{0.401}{63.74}{15.3} & \expTriple{0.604}{86.21}{9.5} \\
$H=16$ & \expTriple{\ranksecond{0.002}}{0.10}{\ranksecond{99.0}} & \expTriple{0.172}{21.34}{39.1} & \expTriple{0.578}{71.71}{9.6} & \expTriple{0.944}{93.34}{5.4} \\
w/o $\omega$ & \expTriple{0.003}{0.11}{98.1} & \expTriple{\ranksecond{0.065}}{\ranksecond{13.30}}{\ranksecond{57.4}} & \expTriple{\rankfirst{0.225}}{\ranksecond{45.30}}{\ranksecond{26.4}} & \expTriple{\ranksecond{0.343}}{72.68}{\ranksecond{19.0}} \\
w/o $\mathcal{L}_{\mathrm{cons}}$ & \expTriple{\ranksecond{0.002}}{0.10}{98.6} & \expTriple{0.143}{19.93}{43.1} & \expTriple{0.389}{70.26}{16.3} & \expTriple{0.615}{94.19}{10.5} \\
w/o $\mathcal{L}_{R}$ & \expTriple{\rankfirst{0.001}}{\ranksecond{0.09}}{\rankfirst{99.5}} & \expTriple{0.120}{17.70}{47.7} & \expTriple{0.365}{62.13}{16.4} & \expTriple{0.569}{89.52}{8.9} \\
w/o $\mathcal{L}_{\omega}$ & \expTriple{\ranksecond{0.002}}{\ranksecond{0.09}}{98.5} & \expTriple{0.088}{16.97}{53.2} & \expTriple{0.302}{66.87}{20.8} & \expTriple{0.436}{92.90}{14.3} \\
\textbf{Ours} & \expTriple{\ranksecond{0.002}}{\rankfirst{0.07}}{98.6} & \expTriple{\rankfirst{0.064}}{\rankfirst{12.64}}{\rankfirst{58.4}} & \expTriple{\ranksecond{0.232}}{\rankfirst{42.47}}{\rankfirst{26.6}} & \expTriple{\rankfirst{0.337}}{\rankfirst{59.70}}{\rankfirst{19.6}} \\
\bottomrule
\end{tabular*}
\endgroup
\end{table*}

\begin{table*}[!tp]
\centering
\caption{\textbf{Pair-trained comparisons at frames 50 and 400.} All methods are trained on \textit{Pair}. Each cell reports position RMSE (m) $\downarrow$ / orientation RMSE ($^\circ$) $\downarrow$ / vIoU (\%) $\uparrow$ / penetration (\%) $\downarrow$ / normalized momentum error $\downarrow$, in that order. We compare methods within each dataset, frame, and simulation timestep. Best results are bolded, and second-best results at $s=1$ are underlined.}
\label{tab:app-extra-movi-s1}
\label{tab:app-extra-movi-coarse}
\label{tab:app-extra-pair}
\vspace{-5pt}
\begingroup
\setlength{\tabcolsep}{3pt}\renewcommand{\arraystretch}{1.08}
\resizebox{\textwidth}{!}{%
\begin{tabular}{@{}lccccc@{}}
\multicolumn{6}{@{}l}{\textbf{(a) Frame 50}} \\
\toprule
\textbf{Method} & $\boldsymbol{s}$ & \textbf{MOVi-A} & \textbf{MOVi-B} & \textbf{MOVi-S} & \textbf{Pair} \\
\midrule
HOPNet & 1 & \ranksecond{0.126}\hspace{0.4pt}/\hspace{0.4pt}\ranksecond{5.88}\hspace{0.4pt}/\hspace{0.4pt}\ranksecond{77.3}\hspace{0.4pt}/\hspace{0.4pt}0.10\hspace{0.4pt}/\hspace{0.4pt}\ranksecond{0.0075} & 0.109\hspace{0.4pt}/\hspace{0.4pt}\ranksecond{5.16}\hspace{0.4pt}/\hspace{0.4pt}74.4\hspace{0.4pt}/\hspace{0.4pt}0.06\hspace{0.4pt}/\hspace{0.4pt}0.0068 & \ranksecond{0.121}\hspace{0.4pt}/\hspace{0.4pt}\ranksecond{4.58}\hspace{0.4pt}/\hspace{0.4pt}76.5\hspace{0.4pt}/\hspace{0.4pt}0.08\hspace{0.4pt}/\hspace{0.4pt}0.0074  & 0.053\hspace{0.4pt}/\hspace{0.4pt}1.56\hspace{0.4pt}/\hspace{0.4pt}83.5\hspace{0.4pt}/\hspace{0.4pt}\ranksecond{0.04}\hspace{0.4pt}/\hspace{0.4pt}0.0030 \\
RigidFormer & 1 & 0.196\hspace{0.4pt}/\hspace{0.4pt}11.24\hspace{0.4pt}/\hspace{0.4pt}73.4\hspace{0.4pt}/\hspace{0.4pt}\ranksecond{0.03}\hspace{0.4pt}/\hspace{0.4pt}0.0090 & \ranksecond{0.106}\hspace{0.4pt}/\hspace{0.4pt}6.64\hspace{0.4pt}/\hspace{0.4pt}\ranksecond{76.1}\hspace{0.4pt}/\hspace{0.4pt}\ranksecond{0.02}\hspace{0.4pt}/\hspace{0.4pt}\ranksecond{0.0048} & 0.130\hspace{0.4pt}/\hspace{0.4pt}8.79\hspace{0.4pt}/\hspace{0.4pt}\ranksecond{78.3}\hspace{0.4pt}/\hspace{0.4pt}\ranksecond{0.01}\hspace{0.4pt}/\hspace{0.4pt}\ranksecond{0.0067}  & \ranksecond{0.038}\hspace{0.4pt}/\hspace{0.4pt}\ranksecond{0.66}\hspace{0.4pt}/\hspace{0.4pt}\ranksecond{87.9}\hspace{0.4pt}/\hspace{0.4pt}\rankfirst{0.00}\hspace{0.4pt}/\hspace{0.4pt}\ranksecond{0.0019} \\
PhysiFormer & 1 & 0.979\hspace{0.4pt}/\hspace{0.4pt}8.63\hspace{0.4pt}/\hspace{0.4pt}13.9\hspace{0.4pt}/\hspace{0.4pt}0.17\hspace{0.4pt}/\hspace{0.4pt}0.5007 & 0.965\hspace{0.4pt}/\hspace{0.4pt}8.15\hspace{0.4pt}/\hspace{0.4pt}11.0\hspace{0.4pt}/\hspace{0.4pt}0.09\hspace{0.4pt}/\hspace{0.4pt}0.4687 & 0.990\hspace{0.4pt}/\hspace{0.4pt}7.32\hspace{0.4pt}/\hspace{0.4pt}10.5\hspace{0.4pt}/\hspace{0.4pt}0.15\hspace{0.4pt}/\hspace{0.4pt}0.5236  & 0.265\hspace{0.4pt}/\hspace{0.4pt}2.67\hspace{0.4pt}/\hspace{0.4pt}47.0\hspace{0.4pt}/\hspace{0.4pt}\rankfirst{0.00}\hspace{0.4pt}/\hspace{0.4pt}0.4501 \\
\textbf{Ours} & 1 & \rankfirst{0.077}\hspace{0.4pt}/\hspace{0.4pt}\rankfirst{5.46}\hspace{0.4pt}/\hspace{0.4pt}\rankfirst{92.5}\hspace{0.4pt}/\hspace{0.4pt}\rankfirst{0.00}\hspace{0.4pt}/\hspace{0.4pt}\rankfirst{0.0005} & \rankfirst{0.060}\hspace{0.4pt}/\hspace{0.4pt}\rankfirst{4.92}\hspace{0.4pt}/\hspace{0.4pt}\rankfirst{91.8}\hspace{0.4pt}/\hspace{0.4pt}\rankfirst{0.00}\hspace{0.4pt}/\hspace{0.4pt}\rankfirst{0.0004} & \rankfirst{0.055}\hspace{0.4pt}/\hspace{0.4pt}\rankfirst{3.96}\hspace{0.4pt}/\hspace{0.4pt}\rankfirst{94.1}\hspace{0.4pt}/\hspace{0.4pt}\rankfirst{0.00}\hspace{0.4pt}/\hspace{0.4pt}\rankfirst{0.0003}  & \rankfirst{0.006}\hspace{0.4pt}/\hspace{0.4pt}\rankfirst{0.56}\hspace{0.4pt}/\hspace{0.4pt}\rankfirst{97.8}\hspace{0.4pt}/\hspace{0.4pt}\rankfirst{0.00}\hspace{0.4pt}/\hspace{0.4pt}\rankfirst{0.0004} \\
\noalign{\vskip 2pt}
\cdashline{1-6}[2pt/2pt]
\noalign{\vskip 2pt}
RigidFormer & 5 & 0.142\hspace{0.4pt}/\hspace{0.4pt}6.36\hspace{0.4pt}/\hspace{0.4pt}78.0\hspace{0.4pt}/\hspace{0.4pt}0.01\hspace{0.4pt}/\hspace{0.4pt}0.0446 & 0.084\hspace{0.4pt}/\hspace{0.4pt}4.74\hspace{0.4pt}/\hspace{0.4pt}80.2\hspace{0.4pt}/\hspace{0.4pt}0.02\hspace{0.4pt}/\hspace{0.4pt}0.0238 & 0.092\hspace{0.4pt}/\hspace{0.4pt}4.85\hspace{0.4pt}/\hspace{0.4pt}82.7\hspace{0.4pt}/\hspace{0.4pt}\textbf{0.00}\hspace{0.4pt}/\hspace{0.4pt}0.0310  & 0.025\hspace{0.4pt}/\hspace{0.4pt}\textbf{0.53}\hspace{0.4pt}/\hspace{0.4pt}92.6\hspace{0.4pt}/\hspace{0.4pt}\textbf{0.00}\hspace{0.4pt}/\hspace{0.4pt}0.0090 \\
\textbf{Ours} & 5 & \textbf{0.070}\hspace{0.4pt}/\hspace{0.4pt}\textbf{5.19}\hspace{0.4pt}/\hspace{0.4pt}\textbf{92.8}\hspace{0.4pt}/\hspace{0.4pt}\textbf{0.00}\hspace{0.4pt}/\hspace{0.4pt}\textbf{0.0020} & \textbf{0.052}\hspace{0.4pt}/\hspace{0.4pt}\textbf{4.46}\hspace{0.4pt}/\hspace{0.4pt}\textbf{92.3}\hspace{0.4pt}/\hspace{0.4pt}\textbf{0.00}\hspace{0.4pt}/\hspace{0.4pt}\textbf{0.0017} & \textbf{0.050}\hspace{0.4pt}/\hspace{0.4pt}\textbf{3.87}\hspace{0.4pt}/\hspace{0.4pt}\textbf{94.3}\hspace{0.4pt}/\hspace{0.4pt}\textbf{0.00}\hspace{0.4pt}/\hspace{0.4pt}\textbf{0.0014}  & \textbf{0.006}\hspace{0.4pt}/\hspace{0.4pt}0.55\hspace{0.4pt}/\hspace{0.4pt}\textbf{97.9}\hspace{0.4pt}/\hspace{0.4pt}\textbf{0.00}\hspace{0.4pt}/\hspace{0.4pt}\textbf{0.0040} \\
\noalign{\vskip 2pt}
\cdashline{1-6}[2pt/2pt]
\noalign{\vskip 2pt}
RigidFormer & 10 & \textbf{0.067}\hspace{0.4pt}/\hspace{0.4pt}\textbf{2.69}\hspace{0.4pt}/\hspace{0.4pt}85.8\hspace{0.4pt}/\hspace{0.4pt}0.01\hspace{0.4pt}/\hspace{0.4pt}0.0773 & \textbf{0.044}\hspace{0.4pt}/\hspace{0.4pt}\textbf{2.11}\hspace{0.4pt}/\hspace{0.4pt}87.0\hspace{0.4pt}/\hspace{0.4pt}0.02\hspace{0.4pt}/\hspace{0.4pt}0.0462 & 0.052\hspace{0.4pt}/\hspace{0.4pt}\textbf{2.27}\hspace{0.4pt}/\hspace{0.4pt}88.3\hspace{0.4pt}/\hspace{0.4pt}\textbf{0.00}\hspace{0.4pt}/\hspace{0.4pt}0.0605  & 0.014\hspace{0.4pt}/\hspace{0.4pt}\textbf{0.40}\hspace{0.4pt}/\hspace{0.4pt}95.5\hspace{0.4pt}/\hspace{0.4pt}0.01\hspace{0.4pt}/\hspace{0.4pt}0.0200 \\
\textbf{Ours} & 10 & 0.070\hspace{0.4pt}/\hspace{0.4pt}4.46\hspace{0.4pt}/\hspace{0.4pt}\textbf{92.7}\hspace{0.4pt}/\hspace{0.4pt}\textbf{0.00}\hspace{0.4pt}/\hspace{0.4pt}\textbf{0.0066} & 0.054\hspace{0.4pt}/\hspace{0.4pt}4.10\hspace{0.4pt}/\hspace{0.4pt}\textbf{92.4}\hspace{0.4pt}/\hspace{0.4pt}\textbf{0.00}\hspace{0.4pt}/\hspace{0.4pt}\textbf{0.0027} & \textbf{0.049}\hspace{0.4pt}/\hspace{0.4pt}3.47\hspace{0.4pt}/\hspace{0.4pt}\textbf{94.4}\hspace{0.4pt}/\hspace{0.4pt}\textbf{0.00}\hspace{0.4pt}/\hspace{0.4pt}\textbf{0.0016}  & \textbf{0.006}\hspace{0.4pt}/\hspace{0.4pt}0.55\hspace{0.4pt}/\hspace{0.4pt}\textbf{97.8}\hspace{0.4pt}/\hspace{0.4pt}\textbf{0.00}\hspace{0.4pt}/\hspace{0.4pt}\textbf{0.0107} \\
\bottomrule
\addlinespace[5pt]
\multicolumn{6}{@{}l}{\textbf{(b) Frame 400}} \\
\toprule
\textbf{Method} & $\boldsymbol{s}$ & \textbf{MOVi-A} & \textbf{MOVi-B} & \textbf{MOVi-S} & \textbf{Pair} \\
\midrule
HOPNet & 1 & 3.489\hspace{0.4pt}/\hspace{0.4pt}\rankfirst{112.92}\hspace{0.4pt}/\hspace{0.4pt}1.5\hspace{0.4pt}/\hspace{0.4pt}0.82\hspace{0.4pt}/\hspace{0.4pt}\ranksecond{0.0220} & 3.276\hspace{0.4pt}/\hspace{0.4pt}\rankfirst{115.84}\hspace{0.4pt}/\hspace{0.4pt}1.3\hspace{0.4pt}/\hspace{0.4pt}\ranksecond{0.63}\hspace{0.4pt}/\hspace{0.4pt}0.0135 & 3.477\hspace{0.4pt}/\hspace{0.4pt}\rankfirst{115.77}\hspace{0.4pt}/\hspace{0.4pt}1.0\hspace{0.4pt}/\hspace{0.4pt}1.05\hspace{0.4pt}/\hspace{0.4pt}0.0221  & 2.475\hspace{0.4pt}/\hspace{0.4pt}\ranksecond{111.51}\hspace{0.4pt}/\hspace{0.4pt}2.2\hspace{0.4pt}/\hspace{0.4pt}7.72\hspace{0.4pt}/\hspace{0.4pt}\ranksecond{0.0005}  \\
RigidFormer & 1 & \ranksecond{3.443}\hspace{0.4pt}/\hspace{0.4pt}120.57\hspace{0.4pt}/\hspace{0.4pt}\ranksecond{5.1}\hspace{0.4pt}/\hspace{0.4pt}\ranksecond{0.81}\hspace{0.4pt}/\hspace{0.4pt}\rankfirst{0.0005} & \ranksecond{2.932}\hspace{0.4pt}/\hspace{0.4pt}\ranksecond{116.87}\hspace{0.4pt}/\hspace{0.4pt}\rankfirst{4.4}\hspace{0.4pt}/\hspace{0.4pt}0.66\hspace{0.4pt}/\hspace{0.4pt}\rankfirst{0.0005} & \ranksecond{3.224}\hspace{0.4pt}/\hspace{0.4pt}119.60\hspace{0.4pt}/\hspace{0.4pt}\ranksecond{4.5}\hspace{0.4pt}/\hspace{0.4pt}\ranksecond{0.69}\hspace{0.4pt}/\hspace{0.4pt}\rankfirst{0.0004}  & \rankfirst{1.368}\hspace{0.4pt}/\hspace{0.4pt}\rankfirst{108.61}\hspace{0.4pt}/\hspace{0.4pt}\rankfirst{7.5}\hspace{0.4pt}/\hspace{0.4pt}\ranksecond{0.78}\hspace{0.4pt}/\hspace{0.4pt}0.0007  \\
PhysiFormer & 1 & 4.369\hspace{0.4pt}/\hspace{0.4pt}121.25\hspace{0.4pt}/\hspace{0.4pt}0.9\hspace{0.4pt}/\hspace{0.4pt}2.04\hspace{0.4pt}/\hspace{0.4pt}0.9322 & 4.377\hspace{0.4pt}/\hspace{0.4pt}120.78\hspace{0.4pt}/\hspace{0.4pt}0.4\hspace{0.4pt}/\hspace{0.4pt}1.03\hspace{0.4pt}/\hspace{0.4pt}0.8882 & 4.480\hspace{0.4pt}/\hspace{0.4pt}119.63\hspace{0.4pt}/\hspace{0.4pt}0.5\hspace{0.4pt}/\hspace{0.4pt}1.60\hspace{0.4pt}/\hspace{0.4pt}0.9755  & 1.790\hspace{0.4pt}/\hspace{0.4pt}121.12\hspace{0.4pt}/\hspace{0.4pt}4.0\hspace{0.4pt}/\hspace{0.4pt}5.54\hspace{0.4pt}/\hspace{0.4pt}0.7553  \\
\textbf{Ours} & 1 & \rankfirst{2.694}\hspace{0.4pt}/\hspace{0.4pt}\ranksecond{118.89}\hspace{0.4pt}/\hspace{0.4pt}\rankfirst{5.4}\hspace{0.4pt}/\hspace{0.4pt}\rankfirst{0.01}\hspace{0.4pt}/\hspace{0.4pt}\rankfirst{0.0005} & \rankfirst{2.587}\hspace{0.4pt}/\hspace{0.4pt}119.43\hspace{0.4pt}/\hspace{0.4pt}\ranksecond{4.2}\hspace{0.4pt}/\hspace{0.4pt}\rankfirst{0.01}\hspace{0.4pt}/\hspace{0.4pt}\ranksecond{0.0006} & \rankfirst{2.366}\hspace{0.4pt}/\hspace{0.4pt}\ranksecond{119.15}\hspace{0.4pt}/\hspace{0.4pt}\rankfirst{4.9}\hspace{0.4pt}/\hspace{0.4pt}\rankfirst{0.01}\hspace{0.4pt}/\hspace{0.4pt}\ranksecond{0.0007}  & \ranksecond{1.511}\hspace{0.4pt}/\hspace{0.4pt}113.25\hspace{0.4pt}/\hspace{0.4pt}\ranksecond{6.6}\hspace{0.4pt}/\hspace{0.4pt}\rankfirst{0.00}\hspace{0.4pt}/\hspace{0.4pt}\rankfirst{0.0004}  \\
\noalign{\vskip 2pt}
\cdashline{1-6}[2pt/2pt]
\noalign{\vskip 2pt}
RigidFormer & 5 & 3.266\hspace{0.4pt}/\hspace{0.4pt}\textbf{116.13}\hspace{0.4pt}/\hspace{0.4pt}\textbf{5.2}\hspace{0.4pt}/\hspace{0.4pt}0.92\hspace{0.4pt}/\hspace{0.4pt}\textbf{0.0027} & 2.898\hspace{0.4pt}/\hspace{0.4pt}\textbf{115.20}\hspace{0.4pt}/\hspace{0.4pt}\textbf{4.5}\hspace{0.4pt}/\hspace{0.4pt}0.49\hspace{0.4pt}/\hspace{0.4pt}\textbf{0.0032} & 2.949\hspace{0.4pt}/\hspace{0.4pt}\textbf{117.20}\hspace{0.4pt}/\hspace{0.4pt}\textbf{5.0}\hspace{0.4pt}/\hspace{0.4pt}0.58\hspace{0.4pt}/\hspace{0.4pt}\textbf{0.0019}  & \textbf{1.349}\hspace{0.4pt}/\hspace{0.4pt}\textbf{102.10}\hspace{0.4pt}/\hspace{0.4pt}\textbf{8.6}\hspace{0.4pt}/\hspace{0.4pt}0.62\hspace{0.4pt}/\hspace{0.4pt}\textbf{0.0030}  \\
\textbf{Ours} & 5 & \textbf{2.566}\hspace{0.4pt}/\hspace{0.4pt}120.68\hspace{0.4pt}/\hspace{0.4pt}3.9\hspace{0.4pt}/\hspace{0.4pt}\textbf{0.11}\hspace{0.4pt}/\hspace{0.4pt}0.0042 & \textbf{2.526}\hspace{0.4pt}/\hspace{0.4pt}122.37\hspace{0.4pt}/\hspace{0.4pt}3.5\hspace{0.4pt}/\hspace{0.4pt}\textbf{0.02}\hspace{0.4pt}/\hspace{0.4pt}0.0036 & \textbf{2.460}\hspace{0.4pt}/\hspace{0.4pt}124.93\hspace{0.4pt}/\hspace{0.4pt}3.1\hspace{0.4pt}/\hspace{0.4pt}\textbf{0.06}\hspace{0.4pt}/\hspace{0.4pt}0.0059  & 1.429\hspace{0.4pt}/\hspace{0.4pt}113.56\hspace{0.4pt}/\hspace{0.4pt}6.7\hspace{0.4pt}/\hspace{0.4pt}\textbf{0.00}\hspace{0.4pt}/\hspace{0.4pt}0.0031  \\
\noalign{\vskip 2pt}
\cdashline{1-6}[2pt/2pt]
\noalign{\vskip 2pt}
RigidFormer & 10 & 3.039\hspace{0.4pt}/\hspace{0.4pt}\textbf{114.67}\hspace{0.4pt}/\hspace{0.4pt}\textbf{5.3}\hspace{0.4pt}/\hspace{0.4pt}0.94\hspace{0.4pt}/\hspace{0.4pt}\textbf{0.0049} & 2.766\hspace{0.4pt}/\hspace{0.4pt}\textbf{115.40}\hspace{0.4pt}/\hspace{0.4pt}\textbf{4.1}\hspace{0.4pt}/\hspace{0.4pt}0.41\hspace{0.4pt}/\hspace{0.4pt}0.0051 & 2.891\hspace{0.4pt}/\hspace{0.4pt}\textbf{116.21}\hspace{0.4pt}/\hspace{0.4pt}\textbf{4.7}\hspace{0.4pt}/\hspace{0.4pt}0.37\hspace{0.4pt}/\hspace{0.4pt}\textbf{0.0044}  & \textbf{1.345}\hspace{0.4pt}/\hspace{0.4pt}\textbf{105.07}\hspace{0.4pt}/\hspace{0.4pt}\textbf{8.6}\hspace{0.4pt}/\hspace{0.4pt}0.33\hspace{0.4pt}/\hspace{0.4pt}\textbf{0.0037}  \\
\textbf{Ours} & 10 & \textbf{2.479}\hspace{0.4pt}/\hspace{0.4pt}120.62\hspace{0.4pt}/\hspace{0.4pt}4.2\hspace{0.4pt}/\hspace{0.4pt}\textbf{0.08}\hspace{0.4pt}/\hspace{0.4pt}0.0053 & \textbf{2.439}\hspace{0.4pt}/\hspace{0.4pt}123.52\hspace{0.4pt}/\hspace{0.4pt}3.9\hspace{0.4pt}/\hspace{0.4pt}\textbf{0.07}\hspace{0.4pt}/\hspace{0.4pt}\textbf{0.0047} & \textbf{2.431}\hspace{0.4pt}/\hspace{0.4pt}125.70\hspace{0.4pt}/\hspace{0.4pt}3.1\hspace{0.4pt}/\hspace{0.4pt}\textbf{0.08}\hspace{0.4pt}/\hspace{0.4pt}0.0059  & 1.406\hspace{0.4pt}/\hspace{0.4pt}113.03\hspace{0.4pt}/\hspace{0.4pt}7.4\hspace{0.4pt}/\hspace{0.4pt}\textbf{0.00}\hspace{0.4pt}/\hspace{0.4pt}0.0039  \\
\bottomrule
\end{tabular}%
}
\endgroup
\end{table*}

\noindent\textbf{MOVi-Trained Comparisons.}
Table~\ref{tab:app-in-domain} compares MOVi-trained methods. We train the pairwise contact model on each target dataset and keep the self-dynamics model fixed after pretraining on \textit{Single}. Our model achieves the highest vIoU at frame 100 across datasets and timesteps. While RigidFormer follows the ground-truth trajectories more closely later in the rollout, it sacrifices physical plausibility, containing more penetrations and incorrect momenta than our model. At $s=1$, our model achieves the lowest penetration and momentum error across all datasets and evaluation intervals. At larger timesteps, our model also achieves lower momentum error than RigidFormer in most evaluation intervals.

\begin{table*}[p]
\centering
\caption{\textbf{MOVi-trained comparisons on MOVi-A, MOVi-B, and MOVi-S.} Each method is trained on the corresponding MOVi training split; our self-dynamics model remains pretrained on \textit{Single} and frozen. Each cell reports position RMSE (m) $\downarrow$ / orientation RMSE ($^\circ$) $\downarrow$ / vIoU (\%) $\uparrow$ / penetration (\%) $\downarrow$ / normalized momentum error $\downarrow$, in that order. Geometry metrics are evaluated at the indicated frame; physical metrics are averaged within the preceding evaluation interval. Best results are bolded; at $s=1$, second-best results are underlined. Comparisons are within each dataset, frame, and simulation timestep.}
\label{tab:app-in-domain}
\label{tab:app-long-a}\label{tab:app-long-b}\label{tab:app-long-s}
\vspace{-4pt}
\begingroup\fontsize{8}{9.5}\selectfont
\setlength{\tabcolsep}{1pt}\renewcommand{\arraystretch}{1.02}
\begin{tabular*}{\textwidth}{@{\extracolsep{\fill}}clcccc@{}}
\toprule
\textbf{Frame} & \textbf{Method} & $\boldsymbol{s}$ & \textbf{MOVi-A} & \textbf{MOVi-B} & \textbf{MOVi-S}\\
\midrule
\multirow{8}{*}{50} & HOPNet & 1 & 0.063 / 5.71 / 87.4 / \rankfirst{0.00} / 0.0021 & 0.051 / 5.22 / 85.4 / \rankfirst{0.00} / 0.0018 & 0.040 / 4.44 / 90.2 / \rankfirst{0.00} / 0.0016 \\
 & RigidFormer & 1 & \rankfirst{0.040} / \rankfirst{4.80} / \ranksecond{92.2} / \ranksecond{0.01} / \ranksecond{0.0008} & \rankfirst{0.030} / \rankfirst{3.29} / \ranksecond{92.7} / \ranksecond{0.01} / \ranksecond{0.0005} & \rankfirst{0.022} / \rankfirst{2.93} / \ranksecond{94.4} / \rankfirst{0.00} / \ranksecond{0.0006} \\
 & PhysiFormer & 1 & 0.787 / 6.95 / 21.2 / 0.05 / 0.5963 & 0.802 / 6.81 / 15.3 / 0.03 / 0.5175 & 0.749 / 5.42 / 18.4 / \ranksecond{0.03} / 0.6671 \\
 & \textbf{Ours} & 1 & \ranksecond{0.047} / \ranksecond{5.48} / \rankfirst{94.2} / \rankfirst{0.00} / \rankfirst{0.0004} & \ranksecond{0.046} / \ranksecond{4.93} / \rankfirst{92.8} / \rankfirst{0.00} / \rankfirst{0.0004} & \ranksecond{0.029} / \ranksecond{3.99} / \rankfirst{95.7} / \rankfirst{0.00} / \rankfirst{0.0003} \\
\noalign{\vskip 1pt}
\cdashline{2-6}[2pt/2pt]
\noalign{\vskip 1pt}
 & RigidFormer & 5 & \textbf{0.029} / \textbf{2.94} / 94.0 / \textbf{0.00} / 0.0030 & \textbf{0.020} / \textbf{2.74} / \textbf{94.0} / \textbf{0.00} / 0.0024 & \textbf{0.017} / \textbf{2.02} / 95.3 / \textbf{0.00} / 0.0026 \\
 & \textbf{Ours} & 5 & 0.036 / 5.21 / \textbf{95.1} / \textbf{0.00} / \textbf{0.0016} & 0.031 / 4.47 / 93.6 / 0.01 / \textbf{0.0017} & 0.028 / 3.90 / \textbf{95.8} / \textbf{0.00} / \textbf{0.0012} \\
\noalign{\vskip 1pt}
\cdashline{2-6}[2pt/2pt]
\noalign{\vskip 1pt}
 & RigidFormer & 10 & \textbf{0.016} / \textbf{1.43} / \textbf{96.4} / 0.01 / 0.0056 & \textbf{0.012} / \textbf{1.23} / \textbf{96.2} / \textbf{0.00} / 0.0042 & \textbf{0.010} / \textbf{0.88} / \textbf{97.0} / \textbf{0.00} / 0.0049 \\
 & \textbf{Ours} & 10 & 0.032 / 4.47 / 95.2 / \textbf{0.00} / \textbf{0.0050} & 0.029 / 4.12 / 93.9 / 0.01 / \textbf{0.0020} & 0.028 / 3.52 / 96.0 / \textbf{0.00} / \textbf{0.0014} \\
\midrule
\multirow{8}{*}{100} & HOPNet & 1 & 0.229 / 19.48 / 65.6 / \ranksecond{0.01} / 0.0017 & 0.191 / 18.96 / 61.2 / \ranksecond{0.01} / \ranksecond{0.0014} & 0.155 / 14.90 / 70.4 / \rankfirst{0.00} / 0.0012 \\
 & RigidFormer & 1 & \rankfirst{0.145} / \rankfirst{17.56} / \ranksecond{76.9} / 0.02 / \ranksecond{0.0008} & \rankfirst{0.108} / \rankfirst{12.68} / \ranksecond{78.1} / 0.03 / \rankfirst{0.0005} & \rankfirst{0.078} / \rankfirst{10.74} / \ranksecond{82.7} / \rankfirst{0.00} / \ranksecond{0.0005} \\
 & PhysiFormer & 1 & 1.505 / 20.44 / 7.9 / 0.59 / 0.4611 & 1.521 / 20.01 / 5.4 / 0.38 / 0.4107 & 1.439 / 14.70 / 5.3 / \ranksecond{0.36} / 0.5040 \\
 & \textbf{Ours} & 1 & \ranksecond{0.174} / \ranksecond{18.32} / \rankfirst{81.8} / \rankfirst{0.00} / \rankfirst{0.0005} & \ranksecond{0.179} / \ranksecond{17.50} / \rankfirst{79.3} / \rankfirst{0.00} / \rankfirst{0.0005} & \ranksecond{0.109} / \ranksecond{13.47} / \rankfirst{86.3} / \rankfirst{0.00} / \rankfirst{0.0003} \\
\noalign{\vskip 1pt}
\cdashline{2-6}[2pt/2pt]
\noalign{\vskip 1pt}
 & RigidFormer & 5 & \textbf{0.120} / \textbf{13.76} / 79.7 / 0.02 / 0.0032 & \textbf{0.090} / \textbf{11.57} / 80.0 / \textbf{0.01} / 0.0023 & \textbf{0.073} / \textbf{8.85} / 84.3 / \textbf{0.00} / 0.0023 \\
 & \textbf{Ours} & 5 & 0.138 / 17.87 / \textbf{83.9} / \textbf{0.00} / \textbf{0.0022} & 0.121 / 16.81 / \textbf{81.5} / \textbf{0.01} / \textbf{0.0018} & 0.105 / 13.39 / \textbf{86.8} / \textbf{0.00} / \textbf{0.0014} \\
\noalign{\vskip 1pt}
\cdashline{2-6}[2pt/2pt]
\noalign{\vskip 1pt}
 & RigidFormer & 10 & \textbf{0.092} / \textbf{11.26} / 82.4 / 0.02 / 0.0058 & \textbf{0.071} / \textbf{8.77} / 81.3 / \textbf{0.01} / 0.0043 & \textbf{0.062} / \textbf{6.58} / 86.3 / 0.01 / 0.0051 \\
 & \textbf{Ours} & 10 & 0.129 / 17.00 / \textbf{84.3} / \textbf{0.01} / \textbf{0.0048} & 0.111 / 16.30 / \textbf{82.0} / 0.02 / \textbf{0.0034} & 0.107 / 13.82 / \textbf{86.9} / \textbf{0.00} / \textbf{0.0026} \\
\midrule
\multirow{8}{*}{200} & HOPNet & 1 & 0.776 / \ranksecond{62.61} / 28.0 / 0.10 / 0.0035 & \ranksecond{0.682} / \ranksecond{62.96} / 24.6 / \ranksecond{0.06} / 0.0028 & 0.550 / \ranksecond{53.42} / 35.4 / \rankfirst{0.00} / 0.0021 \\
 & RigidFormer & 1 & \rankfirst{0.518} / \rankfirst{56.49} / \rankfirst{39.6} / \ranksecond{0.09} / \ranksecond{0.0021} & \rankfirst{0.440} / \rankfirst{49.69} / \rankfirst{36.5} / 0.11 / \ranksecond{0.0017} & \rankfirst{0.315} / \rankfirst{47.32} / \rankfirst{46.9} / \rankfirst{0.00} / \ranksecond{0.0016} \\
 & PhysiFormer & 1 & 2.619 / 67.56 / 2.4 / 1.74 / 0.4971 & 2.611 / 67.21 / 1.5 / 1.15 / 0.3919 & 2.566 / 60.08 / 1.4 / \ranksecond{1.21} / 0.5139 \\
 & \textbf{Ours} & 1 & \ranksecond{0.696} / 65.82 / \ranksecond{34.5} / \rankfirst{0.00} / \rankfirst{0.0011} & 0.741 / 63.20 / \ranksecond{28.3} / \rankfirst{0.01} / \rankfirst{0.0009} & \ranksecond{0.488} / 61.13 / \ranksecond{40.5} / \rankfirst{0.00} / \rankfirst{0.0008} \\
\noalign{\vskip 1pt}
\cdashline{2-6}[2pt/2pt]
\noalign{\vskip 1pt}
 & RigidFormer & 5 & \textbf{0.452} / \textbf{54.40} / \textbf{41.9} / 0.05 / 0.0066 & \textbf{0.408} / \textbf{48.84} / \textbf{37.7} / 0.06 / \textbf{0.0056} & \textbf{0.316} / \textbf{44.88} / \textbf{48.0} / \textbf{0.00} / 0.0057 \\
 & \textbf{Ours} & 5 & 0.592 / 68.40 / 34.8 / \textbf{0.01} / \textbf{0.0063} & 0.581 / 64.59 / 29.2 / \textbf{0.02} / 0.0063 & 0.466 / 64.83 / 40.3 / 0.01 / \textbf{0.0053} \\
\noalign{\vskip 1pt}
\cdashline{2-6}[2pt/2pt]
\noalign{\vskip 1pt}
 & RigidFormer & 10 & \textbf{0.413} / \textbf{50.56} / \textbf{43.2} / 0.04 / 0.0219 & \textbf{0.375} / \textbf{47.04} / \textbf{37.8} / 0.06 / 0.0217 & \textbf{0.311} / \textbf{42.85} / \textbf{48.2} / \textbf{0.00} / 0.0263 \\
 & \textbf{Ours} & 10 & 0.589 / 68.65 / 34.5 / \textbf{0.02} / \textbf{0.0160} & 0.556 / 65.04 / 29.5 / \textbf{0.03} / \textbf{0.0142} & 0.497 / 64.10 / 39.3 / 0.02 / \textbf{0.0117} \\
\midrule
\multirow{8}{*}{300} & HOPNet & 1 & 1.554 / \ranksecond{101.49} / 10.8 / 0.32 / 0.0041 & \ranksecond{1.369} / \ranksecond{104.70} / \ranksecond{9.1} / \ranksecond{0.12} / 0.0031 & \ranksecond{1.152} / \ranksecond{100.63} / \ranksecond{14.1} / \ranksecond{0.01} / 0.0022 \\
 & RigidFormer & 1 & \rankfirst{1.050} / \rankfirst{91.46} / \rankfirst{19.2} / \ranksecond{0.16} / \ranksecond{0.0016} & \rankfirst{0.949} / \rankfirst{91.81} / \rankfirst{16.0} / 0.24 / \ranksecond{0.0014} & \rankfirst{0.738} / \rankfirst{94.28} / \rankfirst{19.9} / \rankfirst{0.00} / \ranksecond{0.0015} \\
 & PhysiFormer & 1 & 3.514 / 101.90 / 1.3 / 3.79 / 0.7515 & 3.549 / 112.09 / 0.7 / 1.82 / 0.6415 & 3.484 / 106.18 / 0.8 / 2.88 / 0.8060 \\
 & \textbf{Ours} & 1 & \ranksecond{1.492} / 104.98 / \ranksecond{11.8} / \rankfirst{0.00} / \rankfirst{0.0008} & 1.554 / 107.13 / 8.5 / \rankfirst{0.00} / \rankfirst{0.0007} & 1.171 / 108.62 / 12.0 / \rankfirst{0.00} / \rankfirst{0.0009} \\
\noalign{\vskip 1pt}
\cdashline{2-6}[2pt/2pt]
\noalign{\vskip 1pt}
 & RigidFormer & 5 & \textbf{0.942} / \textbf{89.22} / \textbf{21.4} / 0.11 / 0.0061 & \textbf{0.890} / \textbf{91.07} / \textbf{17.2} / 0.16 / 0.0057 & \textbf{0.732} / \textbf{92.37} / \textbf{21.1} / \textbf{0.00} / 0.0061 \\
 & \textbf{Ours} & 5 & 1.306 / 112.30 / 10.5 / \textbf{0.00} / \textbf{0.0053} & 1.337 / 109.94 / 8.2 / \textbf{0.02} / \textbf{0.0041} & 1.189 / 118.10 / 9.3 / \textbf{0.00} / \textbf{0.0058} \\
\noalign{\vskip 1pt}
\cdashline{2-6}[2pt/2pt]
\noalign{\vskip 1pt}
 & RigidFormer & 10 & \textbf{0.896} / \textbf{89.57} / \textbf{22.0} / 0.15 / 0.0154 & \textbf{0.830} / \textbf{90.63} / \textbf{17.7} / 0.11 / 0.0126 & \textbf{0.738} / \textbf{90.87} / \textbf{21.2} / \textbf{0.00} / 0.0174 \\
 & \textbf{Ours} & 10 & 1.311 / 113.05 / 10.5 / \textbf{0.01} / \textbf{0.0089} & 1.275 / 111.81 / 8.5 / \textbf{0.03} / \textbf{0.0073} & 1.229 / 118.20 / 9.4 / 0.01 / \textbf{0.0118} \\
\midrule
\multirow{8}{*}{400} & HOPNet & 1 & 2.398 / 113.83 / 5.4 / 0.41 / 0.0065 & \ranksecond{2.090} / \ranksecond{115.36} / \ranksecond{4.7} / \ranksecond{0.11} / 0.0017 & \ranksecond{1.847} / 115.57 / \ranksecond{7.0} / \ranksecond{0.02} / 0.0013 \\
 & RigidFormer & 1 & \rankfirst{1.575} / \rankfirst{106.19} / \rankfirst{11.5} / \ranksecond{0.23} / \ranksecond{0.0010} & \rankfirst{1.426} / \rankfirst{106.44} / \rankfirst{10.2} / 0.18 / \ranksecond{0.0008} & \rankfirst{1.183} / \rankfirst{107.14} / \rankfirst{11.1} / \rankfirst{0.00} / \ranksecond{0.0010} \\
 & PhysiFormer & 1 & 4.320 / \ranksecond{113.59} / 1.1 / 4.67 / 0.8582 & 4.317 / 118.74 / 0.6 / 2.21 / 0.7893 & 4.337 / \ranksecond{115.19} / 0.5 / 2.72 / 0.9513 \\
 & \textbf{Ours} & 1 & \ranksecond{2.348} / 116.94 / \ranksecond{6.5} / \rankfirst{0.00} / \rankfirst{0.0005} & 2.414 / 118.13 / 4.1 / \rankfirst{0.00} / \rankfirst{0.0006} & 1.908 / 118.97 / 5.4 / \rankfirst{0.00} / \rankfirst{0.0007} \\
\noalign{\vskip 1pt}
\cdashline{2-6}[2pt/2pt]
\noalign{\vskip 1pt}
 & RigidFormer & 5 & \textbf{1.444} / \textbf{102.04} / \textbf{13.5} / 0.11 / \textbf{0.0033} & \textbf{1.350} / \textbf{106.19} / \textbf{11.3} / 0.14 / 0.0037 & \textbf{1.196} / \textbf{105.75} / \textbf{11.4} / \textbf{0.00} / \textbf{0.0036} \\
 & \textbf{Ours} & 5 & 2.080 / 121.18 / 5.2 / \textbf{0.00} / 0.0038 & 2.142 / 121.82 / 4.0 / \textbf{0.00} / \textbf{0.0032} & 1.989 / 126.63 / 4.0 / \textbf{0.00} / 0.0062 \\
\noalign{\vskip 1pt}
\cdashline{2-6}[2pt/2pt]
\noalign{\vskip 1pt}
 & RigidFormer & 10 & \textbf{1.379} / \textbf{103.37} / \textbf{14.3} / 0.16 / 0.0075 & \textbf{1.261} / \textbf{107.48} / \textbf{11.5} / 0.09 / 0.0060 & \textbf{1.198} / \textbf{108.30} / \textbf{11.4} / \textbf{0.00} / \textbf{0.0066} \\
 & \textbf{Ours} & 10 & 2.071 / 121.05 / 5.3 / \textbf{0.00} / \textbf{0.0051} & 2.020 / 122.92 / 4.3 / \textbf{0.01} / \textbf{0.0041} & 2.025 / 126.05 / 4.2 / \textbf{0.00} / 0.0069 \\
\bottomrule
\end{tabular*}
\endgroup
\end{table*}

\subsection{Implementation Details}
\label{app:implementation}

\noindent\textbf{Self-Dynamics Model.}
Each object is represented by $P=128$ surface points, with at most $H=8$ historical states. The backbone contains $12$ causal PointST-DiT blocks~\citep{wang2025physctrl,peebles2023dit}, a feature dimension of $512$, and $8$ attention heads. Temporal attention uses rotary positional embeddings. The simulation timestep is embedded using $\log(\Delta t/\Delta t_{\mathrm{ref}})$, with $\Delta t_{\mathrm{ref}}=0.0417\,\mathrm{s}$, corresponding to $s=10$.

The position head uses $K=4$ anchors selected by farthest-point sampling from the initial point cloud. The angular-velocity head predicts an object-level residual. The residual scaling and Kabsch reconstruction follow Eqs.~\eqref{eq:self-anchor-target}--\eqref{eq:self-anchor-kabsch}. Predicted point positions and angular velocities form the next state.

\noindent\textbf{Pairwise Contact Model.}
The pairwise model uses a feature dimension of $256$ and $8$ attention heads. Three attention stages process points within each object, points across the pair, and the current and latest predicted states. For each object, we pool its features and predict its contact response as $K=4$ anchor displacement residuals and an object-level angular-velocity residual. A contact head predicts the gate $\gamma_{ij}$. The translational responses use the mass-weighted projection in Eq.~\eqref{eq:pair-anchor-proj}. The self-dynamics and pairwise contact models share parameters across objects and object pairs, respectively.

During multi-object inference, the self-dynamics model first predicts all objects independently. Collision detection checks rigid-motion interpolations between current and predicted states. For each detected pair in turn, we apply the predicted contact response to update both objects' states before evaluating the next pair. The resulting states are appended to the rolling histories.

\subsection{Training Objectives and Optimization}
\label{sec:supp-training}

We detail the objectives in Sec.~\ref{sec:training-inference}. Let $c(x)$ denote a point cloud's centroid, $x^{\mathrm{c}}=x-c(x)$ its centered coordinates, and $\ell(x)$ its bounding-box diagonal length. We use $\mathrm{MSE}$ for mean squared error over coordinate entries. Expectations average over training samples, and all motion quantities use the world-coordinate frame.

\noindent\textbf{Self-Dynamics Objective.}
We omit the object index here for simplicity. For flow-matching interpolation time $\tau\in(0,1)$, define $x_\tau=(1-\tau)x_{t+1}+\tau\epsilon$, where $\epsilon\sim\mathcal N(0,I)$. The interpolation time $\tau$ is distinct from the simulation timestep $\Delta t$. Let $\hat x_{t+1}$ denote the denoised self-dynamics prediction. The flow-matching objective is
\begin{equation}
\mathcal L_{\mathrm{FM}}
=\mathbb E\!\left[
\mathrm{MSE}\!\left(
\frac{x_\tau-\hat x_{t+1}}{\tau},
\epsilon-x_{t+1}
\right)\right].
\end{equation}

Let $\varphi_t$ and $\hat\varphi_t$ be the rotation vectors obtained by Kabsch alignment from $x_t$ to the ground-truth and predicted next point clouds, respectively. The interval angular-velocity target is $\varphi_t/\Delta t$. The rotation and angular-velocity losses are
\begin{equation}
\begin{aligned}
\mathcal L_R
&=\mathbb E\!\left[
\mathrm{MSE}\!\left(
\frac{\hat\varphi_t}{\Delta t},
\frac{\varphi_t}{\Delta t}
\right)\right],\\
\mathcal L_\omega
&=\mathbb E\!\left[
\mathrm{MSE}\!\left(
\hat\omega_{t+1},
\frac{\varphi_t}{\Delta t}
\right)\right].
\end{aligned}
\end{equation}
The consistency loss compares the centered point prediction with the rotation implied by the predicted angular velocity:
\begin{equation}
\mathcal L_{\mathrm{cons}}
=\mathbb E\!\left[
\frac{\mathrm{MSE}(\hat x_{t+1}^{\mathrm{c}},R_\omega x_t^{\mathrm{c}})}
{(a_t\Delta t)^2}
\right].
\end{equation}
Here, $R_\omega$ is the rotation matrix obtained by integrating $\hat\omega_{t+1}$ over $\Delta t$, and $a_t$ is the root-mean-square distance of the current points from their centroid. The angular-velocity prediction is fixed when computing gradients of this loss.

\noindent\textbf{Self-Dynamics Inference.}
Starting from Gaussian noise at $\tau=1$, we perform four denoising steps with Euler's method to reach $\tau=0$, using the same state history at each step. The final point prediction and angular-velocity output form the next self-predicted state.

\noindent\textbf{Pairwise Contact Objective.}
For each object $o\in\{i,j\}$, the frozen self-dynamics model predicts the state $\tilde s_{t+1}^o=(\tilde x_{t+1}^o,\tilde\omega_{t+1}^o)$ as in Sec.~\ref{sec:problem}. We supervise the point cloud $\hat x_{t+1}^o$ obtained after the pairwise contact update in Sec.~\ref{sec:contact} against the ground-truth point cloud $x_{t+1}^o$.
Let $\ell_o=\ell(x_{t+1}^o)$ denote the object scale.
The position loss is
\begin{equation}
\mathcal L_x
=\mathbb E\!\left[
\frac{1}{2}\sum_{o\in\{i,j\}}
\frac{\|\hat x_{t+1}^o-x_{t+1}^o\|_F^2}
{P\ell_o^2}
\right].
\end{equation}
The contact head predicts a probability $\pi_{ij}$ for the step from $t$ to $t+1$. We set the binary contact target $y_{ij}=1$ if the ground-truth trajectories indicate contact or near-contact during the step, or if the predicted state exhibits greater interpenetration than the corresponding ground-truth state. Otherwise, $y_{ij}=0$. We supervise $\pi_{ij}$ using weighted binary cross-entropy:
\begin{equation}
\begin{aligned}
\mathcal L_{\mathrm{gate}}=-\mathbb E\bigl[&w_+y_{ij}\log\pi_{ij}\\
&+w_-(1-y_{ij})\log(1-\pi_{ij})\bigr].
\end{aligned}
\end{equation}
Here, $w_+$ and $w_-$ balance contact and non-contact examples, respectively. During both training and inference, we binarize $\pi_{ij}$ to obtain the contact gate $\gamma_{ij}$ of Sec.~\ref{sec:contact}.

We also supervise the linear and angular velocity responses to contact using targets $\Delta v_o^*$ and $\Delta\omega_o^*$, respectively, defined relative to the frozen self-dynamics predictions.
\begin{equation}
\begin{aligned}
u_o&=\frac{c(x_{t+1}^o)-c(\tilde x_{t+1}^o)}{\Delta t},\\
\Delta v_o^*
&=u_o-\frac{m_i u_i+m_j u_j}{m_i+m_j},\\
\Delta\omega_o^*
&=\frac{\varphi_t^o}{\Delta t}-\tilde\omega_{t+1}^o.
\end{aligned}
\end{equation}
Here, $\varphi_t^o$ is the rotation vector obtained by Kabsch alignment from $x_t^o$ to the ground-truth point cloud $x_{t+1}^o$. The linear targets satisfy the same mass-weighted balance as the predicted responses. Before contact gating, we obtain the linear velocity response $\Delta v_o^{ij}$ by averaging the projected displacement residuals $\tilde d_{o,k}^{ij}$ from Eq.~\eqref{eq:pair-anchor-proj} over the $K$ anchors and dividing by $\Delta t$. The corresponding angular velocity response is $\Delta\omega_o^{ij}$ from Eq.~\eqref{eq:pair-contact-update}. Let $\ell_{ij}=(\ell_i+\ell_j)/2$ denote the mean object scale. Let $L_{1,\beta}$ denote the smooth-$L_1$ penalty with threshold $\beta$, averaged over coordinates.
\begin{equation}
\begin{aligned}
\mathcal L_{\Delta v}
&=\mathbb E_{\mathrm{contact}}\!\left[
L_{1,\beta}\!\left(
\frac{\Delta t}{\ell_{ij}}
(\Delta v_o^{ij}-\Delta v_o^*)
\right)\right],\\
\mathcal L_{\Delta\omega}
&=\mathbb E_{\mathrm{contact}}\!\left[
L_{1,\beta}\!\left(
\Delta t(\Delta\omega_o^{ij}-\Delta\omega_o^*)
\right)\right].
\end{aligned}
\end{equation}
Here, $\mathbb E_{\mathrm{contact}}$ averages over pairs with $y_{ij}=1$ and weights the two objects in each pair equally.

\noindent\textbf{Optimization.}
We first train the self-dynamics model on \textit{Single} for 40,000 optimizer steps, then freeze it and train the pairwise contact model on \textit{Pair} for 15,000 optimizer steps. We use AdamW with an initial learning rate of $10^{-4}$, $(\beta_1,\beta_2)=(0.9,0.999)$, and weight decay $10^{-2}$. The learning rate follows cosine decay. We train on two NVIDIA H800 GPUs with a per-GPU microbatch size of 64. Each optimizer step accumulates gradients over three microbatches per GPU, one for each timestep multiplier $s\in\{1,5,10\}$, yielding an effective batch size of 384 samples.

Pairwise training uses collision-biased sampling for $75\%$ of temporal windows, allocated to pre-impact, impact, and post-impact windows with probabilities $25\%$, $50\%$, and $25\%$. The rest are sampled uniformly. We set $\beta=0.02$ for the smooth-$L_1$ penalty and feed contact-updated states back into the histories during unrolled training. On each MOVi dataset, we train the pairwise contact model for 15,000 steps with the self-dynamics model frozen, evaluating losses on scene predictions composed across object pairs.

\subsection{Datasets and Evaluation Metrics}
\label{app:evaluation-protocol}

\noindent\textbf{Datasets.}
We follow the MOVi-A, MOVi-B, and MOVi-S splits used by HOPNet~\citep{hopnet2025}. Each scene contains 3-10 rigid objects. MOVi-A uses three shapes (cubes, spheres, and cylinders), MOVi-B expands this set to 11 shapes, and MOVi-S contains only spheres. We generate \textit{Single} and \textit{Pair} from MOVi-B assets using Kubric with PyBullet. \textit{Single} captures the motion of an individual object, while \textit{Pair} also captures contact between two objects. Both types of motion occur in the multi-object MOVi scenes.

We pretrain the self-dynamics model on \textit{Single} and keep it fixed in both training settings. In the pair-trained setting, we train the contact model on \textit{Pair}. Evaluation on MOVi is therefore out of distribution with respect to the number of objects per scene. It tests whether contact responses learned in two-object scenes can be composed to simulate interactions among more objects without further training. In the MOVi-trained setting, we train the contact model on the corresponding MOVi split. All methods use the same training and test splits, as in Sec.~\ref{sec:exp-setup}.

\noindent\textbf{Timesteps and Evaluation Horizons.}
We use simulation timesteps $\Delta t_s=s\delta t$, with $s\in\{1,5,10\}$ and frame interval $\delta t\approx0.00417\,\mathrm{s}$. Each prediction advances by $s$ frames, and each simulation timestep uses an independent autoregressive rollout. We use the same target evaluation frames for all simulation timesteps.

The main text reports results at frames 100, 200, and 300 because these frames span the period when object interactions are most frequent. Here we also report results at frames 50 and 400 to assess simulation errors early in the rollout and over a longer horizon. We evaluate geometry accuracy at each reported frame using position RMSE, orientation RMSE, and vIoU. To assess physical plausibility, we average penetration and normalized momentum error over the rollout interval ending at that frame. These intervals are $(0,50]$, $(50,100]$, $(100,200]$, $(200,300]$, and $(300,400]$. Both groups of metrics are defined below.

\noindent\textbf{Geometry Accuracy.}
At each evaluation frame, we compute each metric per scene and report the average across scenes. For a scene with $N$ objects, let $p_i$ and $\hat p_i$ denote the ground-truth and predicted positions of the dataset-defined origin of object $i$. Let $\alpha_i$ denote the geodesic angle, in degrees, between its predicted and ground-truth orientations. We compute position and orientation RMSE as follows:
\begin{equation}
\begin{aligned}
\mathrm{RMSE}_{\mathrm{pos}}
&=\sqrt{\frac{1}{N}\sum_i\|\hat p_i-p_i\|_2^2},\\
\mathrm{RMSE}_{\mathrm{ori}}
&=\sqrt{\frac{1}{N}\sum_i\alpha_i^2}.
\end{aligned}
\end{equation}
Volumetric IoU compares predicted and ground-truth occupancies $\hat V_i$ and $V_i$ on a $0.1\,\mathrm{m}$ voxel grid:
\begin{equation}
\mathrm{vIoU}
=\frac{100}{N}\sum_i
\frac{|\hat V_i\cap V_i|}{|\hat V_i\cup V_i|}.
\end{equation}

\noindent\textbf{Physical Plausibility.}
Penetration and normalized momentum error are computed from predicted motion and physical parameters, without using ground-truth trajectories. Both are averaged over each evaluation interval. Lower values indicate better physical plausibility.

\noindent\textbf{Penetration.}
For each pair of objects, we measure what percentage of the smaller object's volume lies inside the other object. At each predicted frame, let $\hat B_i$ denote the region occupied by object $i$ according to its collision mesh. For objects $i$ and $j$, this percentage is
\begin{equation}
\frac{\operatorname{vol}(\hat B_i\cap\hat B_j)}
{\min\{\operatorname{vol}(\hat B_i),\operatorname{vol}(\hat B_j)\}}\times 100.
\end{equation}
At each predicted frame, we average over all unordered object pairs, counting pairs with no overlap as zero. For each evaluation interval, we average the frame-level values within each scene and then average across scenes.

\noindent\textbf{Momentum Error.}
We assess the physical plausibility of the predicted motion using the impulse-momentum relation. Contact between objects in a group redistributes linear momentum among them. We therefore compare the predicted change in the group's total linear momentum with the net external impulse from gravity and floor contact.

For each window of three consecutive sampled frames, we enclose each object's motion over the window in a bounding volume. We group objects with overlapping bounding volumes and merge any groups that share an object. An isolated object forms its own group.

The three frames define two successive intervals. For each interval $k\in\{0,1\}$, we compute the velocity $\hat v_{i,k}$ of object $i$ by dividing its predicted center-of-mass displacement by the interval duration. For each group $G$ of total mass $M=\sum_{i\in G}m_i$, the gravitational impulse is $Mg\overline{\Delta t}$, where $g$ is the gravitational acceleration and $\overline{\Delta t}$ is the mean duration of the two intervals. Let $\mathcal C$ denote the set of admissible floor impulses for the group. The normalized momentum error measures how closely gravity and a floor impulse $J\in\mathcal C$ can account for the predicted change in momentum.
\begin{equation}
\begin{aligned}
e_{\mathrm{mom}} &= \frac{1}{D}\min_{J\in\mathcal C}\left\|\sum_{i\in G}m_i(\hat v_{i,1}-\hat v_{i,0})-Mg\overline{\Delta t}-J\right\|_2 .
\end{aligned}
\end{equation}
To normalize the error, we take $D$ to be the larger of the two interval sums $\sum_{i\in G}m_i\|\hat v_{i,k}\|_2$. For nearly stationary groups, we use $Mv_{\min}$ as a lower bound on $D$ to avoid amplifying small momentum discrepancies. We set $v_{\min}=0.1\,\mathrm{m/s}$ in our experiments.

To compute the momentum error, we first check whether floor contact could have contributed to the group's change in momentum. We use a fixed distance threshold of $5\,\mathrm{cm}$ in our experiments. We set $J=0$ if no mesh comes within this threshold of the floor in any of the three frames. Otherwise, we choose the admissible floor impulse $J$ closest to the group's predicted change in momentum after subtracting the gravitational impulse. Its vertical component satisfies $0\le J_z\le J_{\max}$, and friction limits its horizontal component $J_{xy}=(J_x,J_y)$ to $\|J_{xy}\|_2\le\bar\mu J_z$. The gravitational impulse and the group's motion toward the floor give the upper bound
\begin{equation}
J_{\max}=M\|g\|\overline{\Delta t}+(1+\bar r)\sum_{i\in G}m_i u_i .
\end{equation}
For object $i$, $u_i=\max(0,-\hat v_{i,0,z}+d_i^{\max}\|\hat\omega_{i,0,xy}\|_2)$ bounds the speed toward the floor during the first of the two intervals, accounting for both translation and rotation. Here, $d_i^{\max}$ is the maximum distance from the center of mass to a vertex of the collision mesh, and $\hat\omega_{i,0,xy}$ contains the horizontal components of the angular velocity over the same interval. The coefficients $\bar\mu$ and $\bar r$ are the largest effective friction and restitution coefficients over candidate floor contacts. Each effective coefficient is the product of the corresponding object and floor coefficients.

We assign each three-frame window to the evaluation interval containing its final frame. Within each interval, we average the momentum errors over all groups and windows in each scene, then average the scene means.

\end{document}